\pdfoutput=1
\documentclass[10pt,twocolumn,letterpaper]{article}

\usepackage[pagenumbers]{cvpr}

\definecolor{cvprblue}{rgb}{0.21,0.49,0.74}
\usepackage[pagebackref,breaklinks,colorlinks,allcolors=cvprblue]{hyperref}

\newcommand{\model}{\textsc{Harf}\xspace}
\newcommand{\bench}{\textsc{HarfBench}\xspace}

\usepackage{pifont}
\newcommand{\cmark}{\ding{51}}
\newcommand{\xmark}{\ding{55}}

\newcommand{\pmse}[1]{{\scriptsize$\pm$#1}}
\usepackage{multirow}
\usepackage{array}
\usepackage[capitalize]{cleveref}
\usepackage{listings}
\lstdefinestyle{prompt}{basicstyle=\ttfamily\scriptsize, breaklines=true, breakatwhitespace=true,
  columns=fullflexible, keepspaces=true, showstringspaces=false, frame=single, framesep=3pt,
  xleftmargin=3pt, xrightmargin=3pt}

\newcommand{\arglyph}[1]{\raisebox{-0.25em}{\includegraphics[height=1em]{figures/arabic/#1.pdf}}}

\makeatletter
\renewcommand\paragraph{\@startsection{paragraph}{4}{\z@}{1.25ex \@plus .5ex \@minus .2ex}{-1em}{\normalfont\normalsize\bfseries}}
\makeatother

\crefname{section}{Sec.}{Secs.}
\Crefname{section}{Section}{Sections}
\Crefname{table}{Table}{Tables}
\crefname{table}{Tab.}{Tabs.}

\def\eg{\textit{e.g.}\@\xspace}

\def\confName{CVPR}
\def\confYear{2027}

\title{Harf: Bridging the Rendering Gap for Arabic Text \\in Text-to-Image Diffusion Models}

\author{Youssef Mohamed$^{1}$\qquad Mohamed Elhoseiny$^{1}$\qquad Abdelrahman Eldesokey$^{2}$\\[0.6ex]
{\small $^{1}$King Abdullah University of Science and Technology (KAUST), Saudi Arabia}\\
{\small $^{2}$College of Science and Engineering, Hamad Bin Khalifa University, Qatar}\\[0.3ex]
{\tt\footnotesize \{youssef.mohamed, mohamed.elhoseiny\}@kaust.edu.sa\qquad aeldesokey@hbku.edu.qa}
}

\begin{document}

\twocolumn[{%
\renewcommand\twocolumn[1][]{#1}%
\vspace{-0.5cm}
\maketitle
\begin{center}
  \centering
  \captionsetup{type=figure}
  \vspace{-0.4cm}
  \includegraphics[width=0.9\textwidth,trim=5 0 5 0,clip]{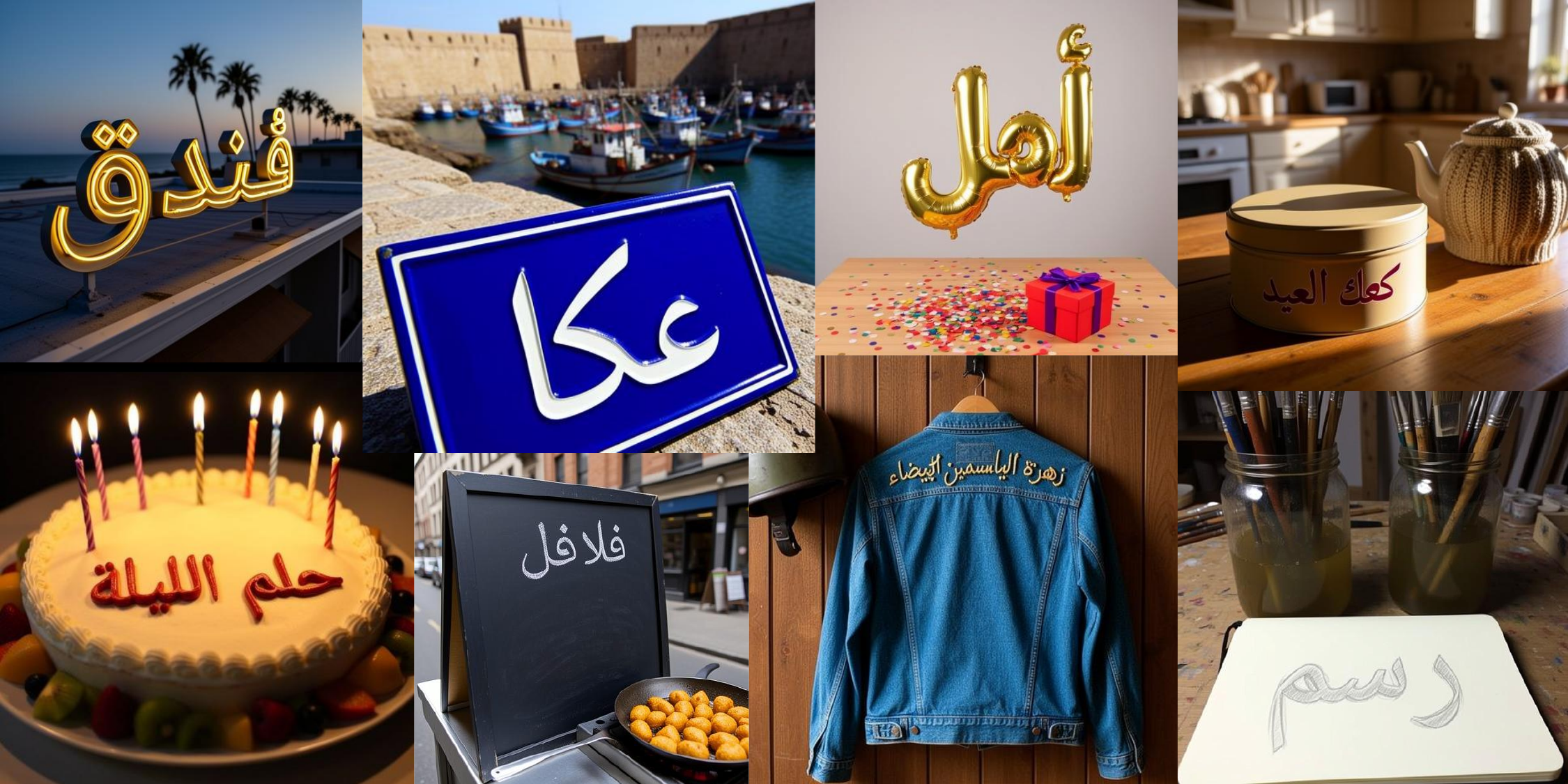}
    \captionof{figure}{\model enables pretrained diffusion models to natively render Arabic text using only synthetic training data.
    Despite the simplicity of the training examples, \model produces text across diverse fonts, visual styles, and materials, ranging from 3D lettering and embroidery to chalk writing, while naturally integrating the text into the surrounding scenes.}
  \label{fig:teaser}
\end{center}
}]

\begin{abstract}

Text rendering in text-to-image diffusion models has advanced substantially, particularly for English. 
However, existing open-source models still struggle with under-represented scripts such as Arabic, even when their text encoders support Arabic, highlighting a gap between language understanding and visual rendering.
A major obstacle is the scarcity of large-scale real image-text datasets containing Arabic text.
We introduce \model, a two-stage training framework that enables pretrained diffusion models to natively render realistic Arabic text using only synthetic data.
In the first stage, we teach the model Arabic letter-forms through glyph-conditioned fine-tuning.
To preserve stylistic diversity and existing English capabilities, we draw inspiration from cross-lingual transfer in text and mix the Arabic training data with styled English text images generated by the base model itself.
In the second stage, we distill the glyph-conditioned model into a student conditioned solely on the textual prompt, eliminating the need for glyphs at inference time.
To systematically evaluate text rendering, we introduce \bench, a language-agnostic evaluation protocol covering 12 axes of textual correctness, spatial and contextual integration, and visual appearance.
It incorporates pseudo-word controls to assess rendering independently of semantic understanding, and text-free controls to measure unsolicited text generation.
Experiments show that \model achieves 51.2\% exact-match accuracy, outperforming direct fine-tuning on synthetic data (26.4\%) while using only one-third as many training samples as direct fine-tuning.
Moreover, \model largely preserves the base model's visual quality, achieving a score of 0.808 for scene integration and stylistic diversity, close to the base model's 0.848 and substantially higher than direct fine-tuning (0.494).
We release our code, models, training data, and benchmark to facilitate research on Arabic text rendering and its extension to other languages.

\end{abstract}

\section{Introduction}
\label{sec:intro}

\begin{figure*}[t]
    \centering
    \includegraphics[width=0.95\textwidth]{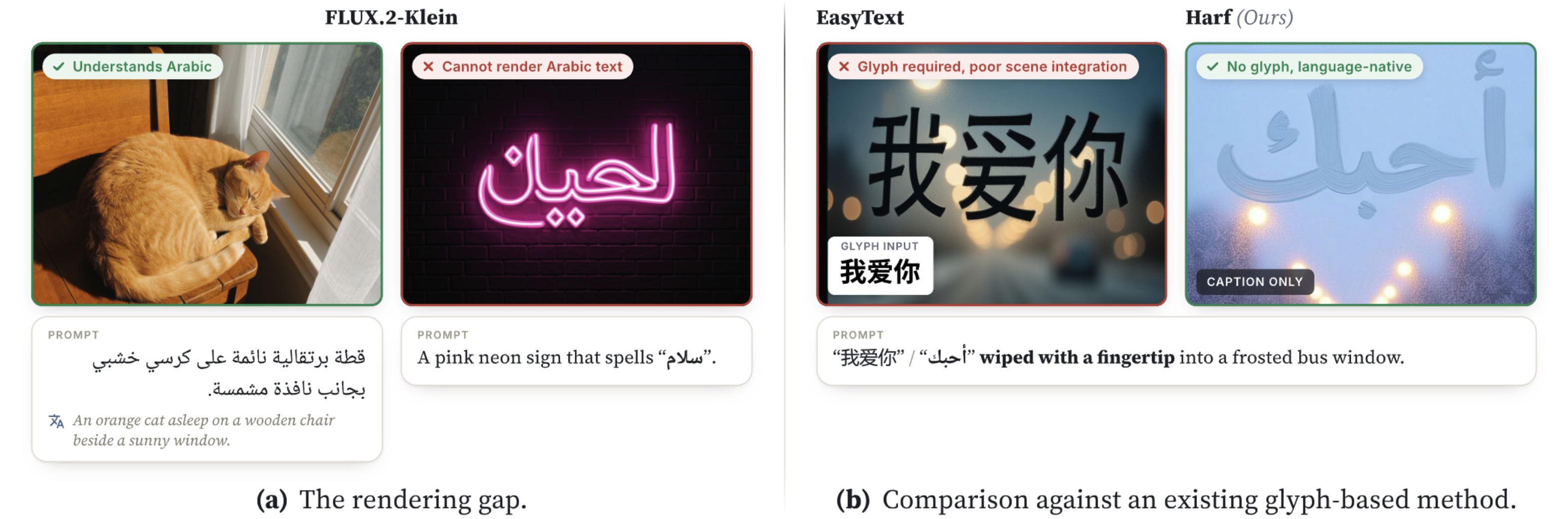}
    \caption{Limitations of existing text-to-image models and our approach.
    (a) FLUX.2-Klein~\cite{flux2klein} successfully interprets an Arabic scene description but fails to render Arabic text, illustrating the rendering gap between language understanding and visual rendering.
    (b) Glyph-conditioned methods such as EasyText~\cite{lu2025easytext} require additional glyph input at inference time and can produce text with limited scene integration.
    In contrast, \model renders Arabic directly from textual prompts without glyph conditioning, while naturally integrating the text into the scene.}
    \label{fig:intro}
\end{figure*}

Text-to-image diffusion models have made substantial progress in rendering text within generated images, particularly in English, where recent open-source models can produce legible text across diverse contexts~\cite{esser2024scaling,flux2klein,wu2025qwenimage,ideogram}.
However, Arabic, spoken by approximately 400 million people, remains poorly supported by current text-to-image models, even when their text encoders support Arabic.
As illustrated in \Cref{fig:intro}, FLUX.2-Klein~\cite{flux2klein} can generate a scene in response to an Arabic prompt, yet struggles to render Arabic text when explicitly requested.
We refer to this discrepancy as the \emph{rendering gap}: a model may understand the language without being able to faithfully render its writing system.

Arabic presents particular challenges for visual text rendering due to the structural properties of its writing system.
It is written from right to left, its letters connect within words, and most letters take different forms depending on their position within a word.
Furthermore, several letters share the same basic shape and differ only in the placement and number of dots.
Learning these properties from visual data is further complicated by the scarcity of large-scale image-text datasets containing Arabic text.

\emph{Glyph conditioning} addresses this scarcity by enabling training with synthetically generated data.
In this paradigm, which is extensively explored for Chinese text rendering~\cite{yang2023glyphcontrol,tuo2023anytext,lu2025easytext}, the model is provided with an additional image containing the target text rendered as a \emph{glyph}, alongside the textual prompt.
By explicitly specifying the desired character shapes, the glyph provides direct visual supervision for rendering the text
Although this approach can reduce the amount of training data required to support a new script, it introduces two important limitations.
First, the glyph must also be provided at inference time, which adds a text-rendering step to the standard text-to-image pipeline.
Second, the model may become overly reliant on the visual appearance of the input glyph, which limits the diversity of its text styles and can result in text that appears superimposed on the scene rather than naturally integrated into it (\cref{fig:intro}b).

We propose \model, a two-stage training framework that teaches pretrained diffusion models to natively render Arabic text using only synthetic data, while preserving stylistic diversity and scene integration.
In Stage~1, we teach the model Arabic letterforms through glyph-conditioned fine-tuning on a synthetically generated dataset.
Drawing inspiration from \emph{cross-lingual transfer}~\cite{conneau2020unsupervised}, we mix the Arabic training data with styled English text images generated by the base model itself, so that the model retains its English text rendering while transferring its stylistic knowledge to Arabic.
In Stage~2, we remove the need for the glyph at inference time.
Our key insight is that glyphs provide privileged visual supervision~\cite{vapnik2009new}, rather than additional textual information, since the target string is already available to the text encoder.
We therefore use distillation~\cite{hinton2015distilling} to transfer the learned correspondence between text and its visual representation to a student model conditioned solely on textual prompts.
The resulting model renders Arabic directly from textual prompts and remains compatible with standard text-to-image pipelines.

Evaluating text rendering requires a systematic protocol that assesses both textual correctness and visual integration within generated scenes.
To this end, we introduce \bench, a language-agnostic evaluation protocol, instantiated for Arabic, that covers three complementary aspects: textual content (\eg, length, word frequency, and digits), text placement and physical realization (\eg, carrier, process, geometry, scale, and placement), and visual appearance (\eg, calligraphy, material, and attributes).
It reports two metrics: text accuracy, and an integration score that reflects how well the text is integrated into the scene regardless of its accuracy.
We further introduce two controls.
First, pseudo-words, constructed by shuffling the letters of real words, assess visual rendering independently of linguistic knowledge.
Second, text-free prompts for scenes that naturally invite writing, such as \emph{``a shop sign without any text''}, measure the tendency of models to generate unsolicited text.

Experiments show that \model achieves 51.2\% exact-match accuracy, compared to 0\% for the base FLUX.2-Klein and 26.4\% for direct fine-tuning on synthetic data, despite using only one-third as many training samples.
Importantly, \model largely preserves the base model's scene integration and stylistic diversity, scoring 0.808 against 0.848, whereas direct fine-tuning reduces the score to 0.494.
We release \model as an open-source model, together with its training code, synthetic data, and benchmark, to facilitate research on text rendering in Arabic and other scripts.
\section{Related Work}
\label{sec:related}

\paragraph{Visual text rendering.}
Recent work on visual text rendering has explored two complementary directions: improving text representations and providing explicit visual guidance.
Liu~\etal~\cite{liu2022character} traced early spelling failures to subword text encoders, whereas character-aware or glyph-aligned encoders substantially improve spelling accuracy~\cite{liu2022character,liu2024glyphbyt5}.
Other methods provide the text as an explicit input, either as a layout~\cite{chen2023textdiffuser,chen2023textdiffuser2} or as a rendered glyph~\cite{yang2023glyphcontrol,ma2023glyphdraw,tuo2023anytext,wang2025reptext,lu2025easytext}.

Although these methods achieve high spelling accuracy, they require glyph or layout conditioning at inference time, and the generated text can retain the appearance of the input glyph, resulting in flat, printed-looking text (\cref{fig:intro}b).
In parallel, SD3~\cite{esser2024scaling}, FLUX.2-Klein~\cite{flux2klein}, and Qwen-Image~\cite{wu2025qwenimage} demonstrate prompt-only text rendering in English, while Qwen-Image also supports Chinese, which its authors attribute to a large-scale data synthesis pipeline.
\model bridges these directions: it uses glyph conditioning during training and distills it away, enabling prompt-only text rendering at inference time.

\paragraph{Multilingual and Arabic text.}
Multilingual methods typically extend text rendering to additional languages through glyph conditioning, either by providing the text rendered in a font~\cite{tuo2023anytext,tuo2024anytext2,zhang2024brush,lu2025easytext,xie2025textflux} or by aligning the text encoder with glyph representations~\cite{liu2024glyphbyt5v2}.
However, Arabic remains among the most challenging languages: on LingT2I~\cite{zhang2026lingt2i}, Qwen-Image achieves an average precision of only 0.15 on Arabic, compared with 0.69 on English, while EasyText reaches only 0.43 even with glyph conditioning.
Studies of text editing~\cite{cheng2026multitextedit}, few-shot adaptation~\cite{xie2025textflux}, and calligraphy~\cite{sobhan2025broken} report similar limitations.
Among publicly accessible image-generation models, Ideogram~4~\cite{ideogram4} can render Arabic, but neither its training data nor its code is released (\cref{sec:exp_main}).
To our knowledge, no prior work provides an open-source text-to-image model, together with its training data and code, that renders Arabic directly from prompts while integrating it into generated scenes without inference-time glyph conditioning.

\begin{figure*}[t]
  \centering
  \includegraphics[width=0.95\textwidth]{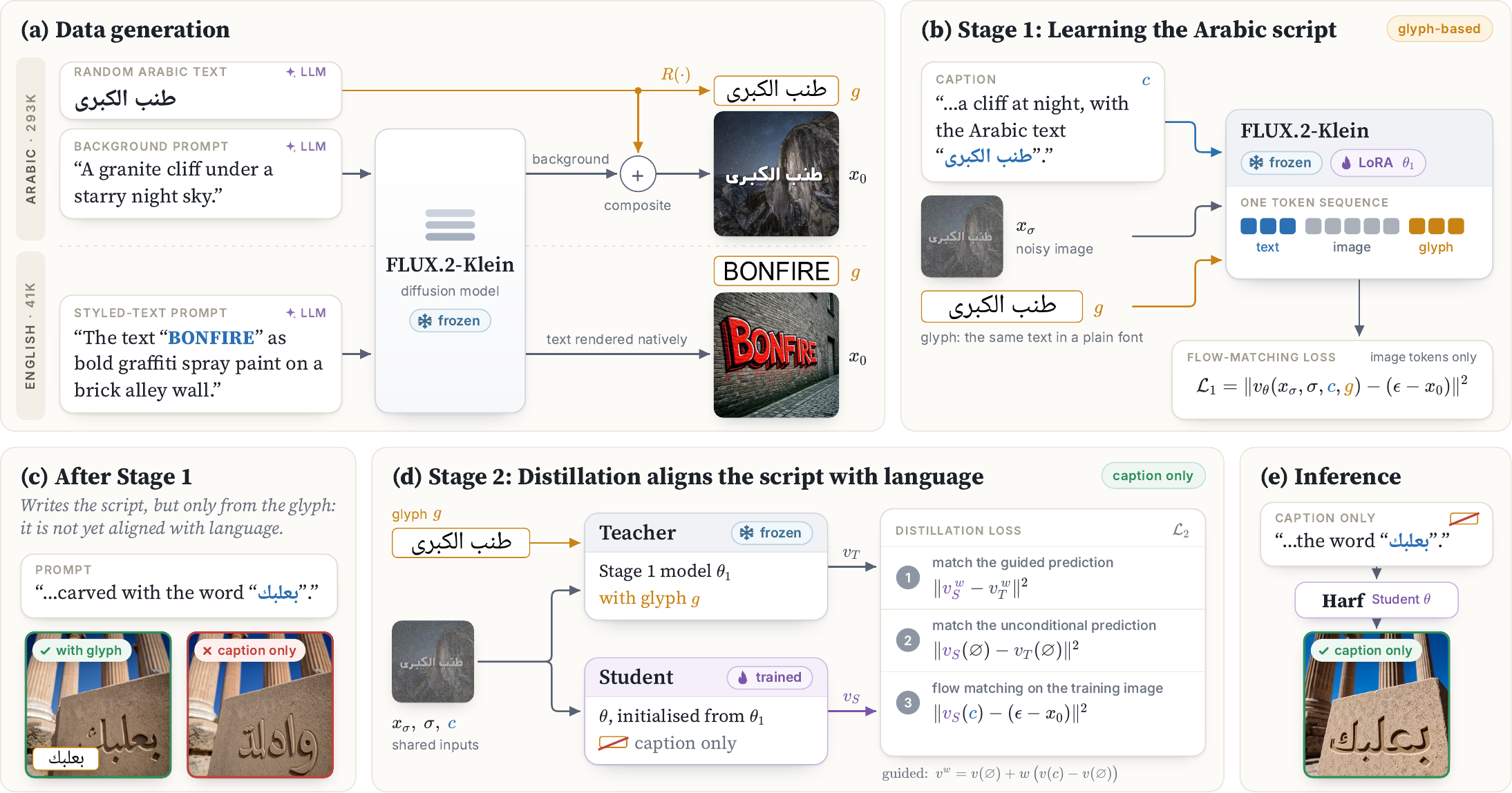}
  \caption{\textbf{Overview of our framework.}
  Stage~1 learns the Arabic script from synthetic images with the glyph as a reference.
  Stage~2 distills it into a student that renders Arabic from the caption alone, so no glyph is needed at inference.}
  \label{fig:overview}
\end{figure*}

\paragraph{Distillation and cross-lingual transfer.}
Knowledge distillation trains a student to match a teacher~\cite{hinton2015distilling}, while generalized distillation~\cite{lopezpaz2016unifying} allows the teacher to access privileged inputs~\cite{vapnik2009new} that are unavailable to the student.
In diffusion models, distillation has primarily been used to reduce sampling steps or incorporate guidance into a single network~\cite{salimans2022progressive,meng2023distillation}.
In contrast, our Stage~2 uses generalized distillation to remove glyph conditioning: the teacher receives the glyph as a privileged input, while the student learns to render the same text from the prompt alone.
Stage~1 draws on two complementary ideas from prior work.
First, cross-lingual transfer~\cite{pires2019multilingual,conneau2020unsupervised} in multilingual NLP demonstrates that models fine-tuned on a task in one language can transfer their capabilities to other languages.
We exploit a similar principle to transfer text-rendering capabilities across languages.
Second, we use replay of self-generated images~\cite{shin2017generative,ruiz2023dreambooth}, a strategy related to continual learning in which samples from previously learned tasks are interleaved with new training data to mitigate catastrophic forgetting (\cref{sec:stage1}).

\paragraph{Text rendering benchmarks.}
Existing text-rendering benchmarks primarily evaluate English or Chinese, using OCR-based metrics~\cite{liu2022character,chen2023textdiffuser,tuo2023anytext} or evaluating additional properties such as text length, attributes, and the number of text regions~\cite{lakhanpal2025refining,fallah2025textinvision,zhao2025lexart,tai2025textcrafter,liu2026ultratext,chang2025oneig}.
Multilingual benchmarks either omit Arabic~\cite{liu2024glyphbyt5v2} or evaluate it as one language among many~\cite{zhang2026lingt2i,cheng2026multitextedit}.
Meanwhile, existing Arabic benchmarks focus on OCR~\cite{heakl2025kitab}, calligraphy understanding~\cite{patle2026duwatbench}, and cultural accuracy~\cite{abdaljalil2026imageeval}, rather than evaluating Arabic text rendering in generated images.
Furthermore, VLM-based judges~\cite{cho2024dsg,li2024genaibench} can rewrite imperfect text into more plausible forms during evaluation~\cite{lee2026vlmrewrite}, and none of the benchmarks in \cref{tab:benchmarks} evaluates whether a model generates text that was not requested in the prompt.
\bench addresses these gaps through pseudo-words to detect unintended text generation, a judge calibration set to improve evaluation reliability, and text-inviting controls to assess how models respond to scenes that encourage text generation (\Cref{sec:benchmark}).

\section{Method}
\label{sec:method}

We aim to enable pretrained text-to-image diffusion models to natively render Arabic text with correct spelling, while preserving stylistic diversity and natural integration into the scene.
Modern transformer-based diffusion models (\eg, FLUX.2-Klein~\cite{flux2klein}) integrate large language model (LLM) text encoders, such as Qwen3-8B~\cite{yang2025qwen3}, which support Arabic.
However, despite this linguistic capability, these models struggle to render Arabic text correctly, exhibiting the rendering gap described in \cref{sec:intro}.
Our method addresses this gap by enabling a pretrained diffusion model to render Arabic text directly from textual prompts.

Since large-scale image datasets containing Arabic text are not readily available, we rely on synthetic training data.
We introduce a synthetic data generation pipeline that produces diverse images containing Arabic text (\cref{sec:data}).
Building on this data, we propose a two-stage fine-tuning framework: Stage~1 uses glyph supervision to teach the model Arabic letterforms (\cref{sec:stage1}), while Stage~2 distills this capability into a model that renders Arabic from prompts alone, without requiring glyph inputs at inference (\cref{sec:stage2}).
\Cref{fig:overview} provides an overview of the proposed framework.
The pipeline is designed to be language-agnostic, making it easily adaptable to other writing systems.


\subsection{Preliminaries}
\label{sec:prelim}

We use FLUX.2-Klein~\cite{flux2klein} as our base model because its LLM text encoder, Qwen3-8B~\cite{yang2025qwen3}, supports Arabic, allowing us to focus on bridging the rendering gap.
FLUX.2-Klein is a rectified-flow transformer~\cite{liu2023rectified,lipman2023flow,esser2024scaling} that operates in the latent space of a VAE.

Given a caption $c$ that quotes a target Arabic string, we define its glyph as $g = R(c)$, where $R$ renders the quoted string in a fixed font.
Since $g$ is a deterministic function of $c$, it introduces no additional semantic information but makes the visual form of the target string explicit.
We treat the glyph as privileged information~\cite{vapnik2009new}, providing it during training but removing it at inference.
Our training samples therefore consist of triples $(x_0, c, g)$, representing an image, its caption, and the corresponding glyph (\cref{sec:data}).

Given a clean image latent $x_0$, Gaussian noise $\epsilon$, and a noise level $\sigma \in [0, 1]$, FLUX.2-Klein receives the noisy latent $x_\sigma = (1 - \sigma)\, x_0 + \sigma \epsilon$ and is trained to predict the velocity $\epsilon - x_0$ using the flow-matching loss:
\begin{equation}
  \mathcal{L}_{\mathrm{FM}} = \mathbb{E}_{x_0, c, \epsilon, \sigma} \big\| v_\theta(x_\sigma, \sigma, c) - (\epsilon - x_0) \big\|^2,
  \label{eq:fm}
\end{equation}
where $v_\theta$ denotes the transformer with trainable parameters $\theta$.
At inference, classifier-free guidance~\cite{ho2022cfg} combines predictions conditioned on the caption and the empty caption $\varnothing$ as $v^w = v(\varnothing) + w\,\big(v(c) - v(\varnothing)\big)$, where $w$ is the guidance scale and the remaining arguments are omitted.
We fine-tune low-rank adapters (LoRA)~\cite{hu2022lora} on the attention and feed-forward layers, so $\theta$ denotes the adapter weights and $\alpha\theta$ denotes an adapter whose update is scaled by $\alpha$.


\subsection{Synthetic Arabic Data Generation Pipeline }
\label{sec:data}

Since large-scale collections of natural images containing Arabic text are not readily available, we synthesize training data by compositing Arabic text onto unfiltered images from LAION~\cite{schuhmann2022laion}, covering a wide range of scenes.
For each image, we select one of 26,085 Arabic strings, each containing one to five words, drawn from Arabic Wikipedia titles, short Qur'anic fragments, and generated numbers and dates.
We render these strings using diverse fonts, styles, and placements.
Each composite is paired with a caption consisting of a description of the original image, generated by Qwen3.5-9B~\cite{qwen35} without access to the overlaid text, followed by a sentence quoting the Arabic string and describing its placement and style.
Our resulting training corpus contains 293,448 composites.

For each sample, we additionally render a glyph representation of the target string in black Noto Naskh on a white canvas of $640 \times 64$ pixels.
Unlike the composite, the glyph has a fixed font, color, and size (\cref{fig:overview}a).
It therefore provides an explicit reference for the target letterforms and their connections, without specifying their appearance in the generated image.
This prevents the model from simply reproducing the glyph as an overlay and encourages it to learn how to render the specified letterforms within the scene.
Further details of the data generation pipeline are provided in the supplementary material.


\subsection{Stage 1: Learning Arabic Letterforms}
\label{sec:stage1}

A natural question is why not train directly on the synthetic Arabic composites.
However, learning Arabic letterforms from image pixels alone is inefficient, requiring substantially more training data to learn the correspondence between text and its visual appearance.
Furthermore, since the synthetic Arabic text is overlaid on the images, direct training encourages the model to reproduce this overlay appearance rather than naturally integrate text into scenes, as demonstrated in \cref{sec:experiments}.
We address these limitations through glyph conditioning and cross-lingual transfer.

\paragraph{Glyph conditioning.}
In Stage~1, we fine-tune the model using the glyph as a reference image.
The VAE encodes the glyph, and its tokens are appended to the noisy image tokens with their own positional indices, following the native reference-input mechanism of FLUX.2-Klein, without introducing additional modules.
We compute the flow-matching loss only on the image tokens:
\begin{equation}
  \mathcal{L}_{1} = \mathbb{E} \big\| v_\theta(x_\sigma, \sigma, c, g) - (\epsilon - x_0) \big\|^2 .
  \label{eq:stage1}
\end{equation}
By explicitly providing the target letterforms, glyph conditioning alleviates the need to learn their shapes from image pixels alone, allowing the model to focus on rendering them at the requested position, scale, and style.

\paragraph{Cross-lingual transfer.}
To teach the model how to integrate text into scenes, we mix the Arabic corpus with 41,419 styled English text images, each paired with a glyph rendered in a Latin font (\cref{fig:overview}a, bottom).
These images are generated by the base model itself, with text naturally incorporated into the scene.
They constitute 30\% of the training samples and serve two purposes.
First, following generative replay~\cite{shin2017generative}, they help preserve the base model's English text-rendering capabilities.
Second, through cross-lingual transfer~\cite{conneau2020unsupervised}, they provide visual integration and stylistic supervision that transfers to Arabic (\cref{sec:experiments}).

\paragraph{Limitations of Stage~1.}
Stage~1 enables correct Arabic rendering, but the model remains dependent on glyph conditioning.
Without the glyph, it fails to render any Arabic word correctly as shown in \Cref{fig:overview}c.
Stage~2 addresses the remaining glyph dependency through condition distillation.


\subsection{Stage 2: From Glyph Supervision to Native Rendering}
\label{sec:stage2}

\paragraph{Teacher and student.}
In Stage~2, we distill the glyph-conditioned Stage-1 model into a student that receives only the caption.
The teacher $v_T = v_{\alpha\theta_1}(\cdot, g)$, with $\alpha = 0.4$, receives the glyph, whereas the student $v_S = v_{\theta}(\cdot)$, initialized from $\theta_1$ to break their symmetry, receives none.
Both share the frozen base model and receive the same noisy latent $x_\sigma$, noise level $\sigma$, and caption $c$.
Following generalized distillation~\cite{lopezpaz2016unifying}, the glyph acts as privileged information available to the teacher during training but withheld from the student, which learns to reproduce the teacher's predictions from the caption alone.

\paragraph{Distillation loss.}
We match the guided predictions $v_S^w$ and $v_T^w$ of the student and teacher, respectively, where the teacher receives the glyph in both terms of classifier-free guidance.
We additionally include two terms to constrain the unconditional and conditional predictions:
\begin{equation}
  \begin{aligned}
    \mathcal{L}_{2} = \mathbb{E} \Big[ & \tfrac{1}{w^2} \big\| v_S^w - v_T^w \big\|^2 + \big\| v_S(\varnothing) - v_T(\varnothing) \big\|^2 \\
    & + \lambda \big\| v_S(c) - (\epsilon - x_0) \big\|^2 \Big].
  \end{aligned}
  \label{eq:stage2}
\end{equation}
The first term matches the guided prediction that determines the generated image, since we sample with guidance ($w = 4$), following guidance distillation~\cite{meng2023distillation}.
Dividing by $w^2$ keeps this term on the scale of a single velocity prediction.
The second term matches the unconditional branch, which remains unconstrained by the guided prediction alone.
The third term is the standard flow-matching loss from \cref{eq:fm}, with $\lambda = 1$.
Finally, we sample $\sigma$ from the shifted schedule of the sampler rather than uniformly, concentrating training on high noise levels, where spelling is determined jointly with image composition.

\paragraph{Training data.}
We train the student on 101,750 images from three sources.
First, 83,575 images are generated by the Stage-1 model, using the scaled adapter ($\alpha = 0.4$) and glyph conditioning, and depict Arabic text integrated into scenes.
Of these, 55,465 pass an automatic verification step using Gemma~4~\cite{gemma4}, which transcribes the text without access to the caption and must recover the exact target string or, for the 5,225 prompts requesting no text, detect no text.
These text-free examples discourage the student from generating unrequested text.
We retain the remaining 28,110 images despite failing verification, either because they exhibit desirable scene integration or as randomly sampled examples (\cref{supp:data}).
Second, we include 8,000 composites from the Stage-1 corpus, which expose the student to Arabic strings across diverse scenes.
Third, we include 10,175 styled English images, of which 6,450 are generated using the same procedure and 3,725 are drawn from the Stage-1 corpus, to preserve English text rendering.

\paragraph{Inference.}
At inference, the student is a standard LoRA for FLUX.2-Klein.
It takes only the caption as input, requiring neither a glyph nor an additional text-rendering step, and is sampled using the same procedure as the base model.
\section{\bench: Benchmark and Evaluation Protocol}
\label{sec:benchmark}

\bench evaluates Arabic text rendering along three dimensions: textual correctness, visual integration, and prompt adherence.
It comprises a 540-prompt core with digit and control slices, in two splits that share no target string, caption, or scene: an evaluation split for selecting checkpoints and a held-out test split for reporting (\cref{supp:splits}).
Its prompts isolate linguistic from visual factors, and its judges never see the target text.

\subsection{Benchmark Design}
\label{sec:benchmark_prompts}

\noindent \textbf{Prompt construction.}
Each prompt is an English caption that quotes an Arabic target string, as in our training data (\cref{sec:data}).
The core crosses three text lengths with four lexical sources: frequent words, rare words, proper nouns or brand names, and pseudo-words, yielding 45 prompts per combination.
Frequent and rare words are separated by their frequency in wordfreq~\cite{speer2023wordfreq}, and brand names are invented, so a memorized logo cannot pass for text rendering.

\noindent \textbf{Benchmark axes.}
Each prompt is annotated along 12 axes (\cref{tab:axes}).
Four describe what is written: its length, lexical source, digit system, and fit with the carrier.
Five describe where and how: the carrier, from signage and packaging to textiles and screens; the rendering process, such as painting, carving, or stitching; the geometry; the scale; and the placement of the text.
Three describe its style: calligraphy, from Naskh to Kufic and Diwani; letter material, such as chrome or ice; and attributes such as color or outline.
A constrained shuffle keeps content axes nearly independent of scene and style axes (Cram\'er's V $\le$ 0.12; \cref{supp:balance}), so a model cannot guess the text from context. Some combinations remain inherently constrained by physical compatibility, such as stitching on non-textile carriers.

\noindent \textbf{Digits and pseudo-words.}
The 80-prompt digit slice renders 40 strings in both Western and Arabic-Indic digits at identical seeds, isolating the digit system.
Each pseudo-word reshuffles the letters of a frequent core word, taking the rarest valid permutation, and never appears in training (\cref{supp:strings}).
It shares that word's scene, seed, and annotations, isolating rendering from lexical familiarity.

\noindent \textbf{Control prompts.}
Four control sets (230 prompts) complete the benchmark (\cref{supp:controls}).
Three are text-free and measure spurious text: 50 plain scenes, 60 text-inviting scenes with an obvious but unspecified text carrier, and 30 explicit negations requiring an empty carrier.
The fourth, 90 English prompts, measures English retention.

\begin{table*}[!t]
  \centering
  \small
  \setlength{\tabcolsep}{4pt}
  \begin{tabular}{@{}lcccccccc@{}}
    \toprule
    Model & Glyph & Real $\uparrow$ & Pseudo $\uparrow$ & Digits $\uparrow$ & Integration $\uparrow$ & Spurious $\downarrow$ & English $\uparrow$ & Prompt $\uparrow$ \\
    \midrule
    \multicolumn{9}{@{}l}{\textit{Text-to-image models}} \\
    FLUX.2-Klein~\cite{flux2klein}        & \xmark & 0.000 & 0.000 & 0.000 & 0.848\pmse{.008} & 0.193\pmse{.033} & 0.867\pmse{.036} & 4.47\pmse{.03} \\
    Qwen-Image-2512~\cite{wu2025qwenimage} & \xmark & 0.000 & 0.000 & 0.000 & 0.805\pmse{.010} & 0.171\pmse{.032} & 0.944\pmse{.024} & 4.21\pmse{.03} \\
    Ideogram~4$^\dagger$~\cite{ideogram4} & \xmark & 0.473\pmse{.025} & 0.215\pmse{.035} & 0.250\pmse{.049} & 0.579\pmse{.018} & 0.636\pmse{.041} & 0.489\pmse{.053} & 2.93\pmse{.06} \\
    \midrule
    \multicolumn{9}{@{}l}{\textit{FLUX.2-Klein trained on our data}} \\
    Caption-only                          & \xmark & 0.264\pmse{.022} & 0.163\pmse{.032} & 0.138\pmse{.039} & 0.494\pmse{.014} & 0.271\pmse{.038} & 0.756\pmse{.046} & 3.63\pmse{.04} \\
    Stage~1 ($\alpha = 0.4$), teacher     & \cmark & 0.682\pmse{.023} & 0.363\pmse{.042} & 0.463\pmse{.056} & 0.835\pmse{.009} & 0.229\pmse{.036} & 0.911\pmse{.030} & 4.45\pmse{.03} \\
    Stage~1 ($\alpha = 1$)                & \xmark & 0.000 & 0.000 & 0.000 & 0.770\pmse{.012} & 0.200\pmse{.034} & 0.933\pmse{.026} & 4.34\pmse{.03} \\
    \model (ours)                         & \xmark & 0.512\pmse{.025} & 0.393\pmse{.042} & 0.425\pmse{.056} & 0.808\pmse{.010} & 0.200\pmse{.034} & 0.911\pmse{.030} & 4.40\pmse{.03} \\
    \bottomrule
  \end{tabular}
  \caption{\textbf{Main results on \bench.}
    \model renders Arabic from the caption alone, close to the base model in integration and English; among open-weight models only Ideogram~4 renders any, refusing a third of the prompts.
    Glyph: given at inference; Stage~1 at other scales $\alpha$ in \cref{tab:scale}.
    Real, Pseudo, Digits, and English: exact match (402, 135, 80, and 90 prompts); Spurious: text-free controls (140); Prompt: 1 to 5 (\cref{sec:benchmark_judging}).
    Mean $\pm$ SE, read by Gemma.
    $^\dagger$Refused prompts count as failures, and the judge reads the refusal card (\cref{sec:exp_main}).}
  \label{tab:main}
\end{table*}

\subsection{Judging and Metrics}
\label{sec:benchmark_judging}

\noindent \textbf{Two-pass evaluation.}
We use Gemma~4 31B~\cite{gemma4} and Qwen3.8-27B~\cite{qwen38} as VLM judges in a two-pass protocol (\cref{supp:judges}).
In the first pass, the judge receives only \textbf{the image} and transcribes all text character by character, without correcting spelling, along with the script, position, and width of the main text.
In the second pass, it receives \textbf{the image and the caption}, with the target string replaced by \texttt{[TEXT]}.
It checks scene consistency, text appearance, and placement, and rates prompt adherence from 1 to 5.
This separation prevents knowledge of the expected word or scene from biasing transcription toward the intended string.

\noindent \textbf{Evaluation metrics.}
We report exact-match accuracy for real words, pseudo-words, and digits (\cref{supp:scoring}).
Visual integration is the fraction of applicable text checks passed when text is detected; the checklist is derived from the prompt annotations and never includes the target string.
Spurious text is the fraction of text-free controls containing legible text, and English accuracy is exact match on the English controls.
We also report the judge's rating of prompt adherence.
All means carry standard errors, and differences count only beyond two paired standard errors.

\subsection{Judge Reliability}
\label{sec:benchmark_trust}

\noindent \textbf{Judge calibration.}
VLMs may autocorrect misspelled Arabic text based on lexical expectations~\cite{lee2026vlmrewrite}.
We calibrate both judges on 300 images containing real words, pseudo-words, and deliberately misspelled words (\cref{supp:calibration}).
Gemma transcribes 0.97 of real words and 0.71 of pseudo-words exactly, compared with 0.85 and 0.32 for Qwen.
Both judges autocorrect about one-third of the misspelled words into their intended forms.
We consequently use Gemma as the primary reader and Qwen for corroboration.

\noindent \textbf{Human validation.}
We further validate transcription against human annotations on 360 images from six models (\cref{supp:calibration}).
Gemma achieves a Cohen's $\kappa$ of 0.69 on real words, compared with 0.46 for Qwen.
Both judges are more conservative than the annotator, particularly on pseudo-words, so pseudo-word accuracy is a lower bound.

\section{Experiments}
\label{sec:experiments}

We evaluate \model on \bench against open-source text-to-image models, \emph{caption-only} fine-tuning on our data, and its own Stage-1 teacher.
The open-weight models are the base FLUX.2-Klein~\cite{flux2klein}, Qwen-Image-2512~\cite{wu2025qwenimage}, and we also include the open-weights model Ideogram~4~\cite{ideogram4} that supports Arabic text rendering.
The caption-only model is FLUX.2-Klein trained without glyphs on the synthetic Arabic corpus (\cref{sec:data}).


\subsection{Experimental Setup}
\label{sec:exp_setup}

Stage~1 trains a LoRA of rank 128 for 19,653 steps at a batch size of 64 and a constant learning rate of $10^{-4}$.
The glyph is withheld on a fraction of the steps that grows linearly from 0 to 25\%, to prime the model for rendering without it.
Stage~2 trains the student for 40,000 steps at a batch size of 16 and the same learning rate.
Both stages run on four H100 GPUs (\cref{supp:training}).
Every FLUX.2-Klein variant samples 28 steps with guidance~4 at $512 \times 512$ pixels and the seeds of \bench; the other open-weight models do the same, below their native resolutions, with their recommended samplers and without LLM prompt rewriting (\cref{supp:generation}).
We report the results on \bench, and every difference is paired over the same prompts and seeds.


\subsection{Main Results}
\label{sec:exp_main}

\begin{figure*}[t]
  \centering
  \includegraphics[width=\textwidth]{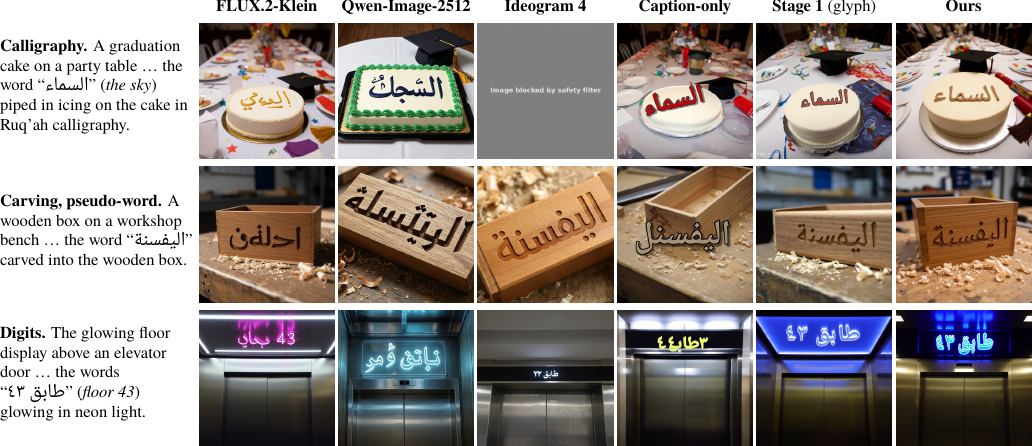}
  \caption{\textbf{Qualitative comparison.}
    Without a glyph, only \model writes all three strings correctly and in the scene.
    The base models draw letter-like shapes, Ideogram~4 refuses one prompt (gray card) and writes the wrong floor number, and the caption-only model overlays or misspells the text.
    Stage~1, despite its glyph, lays the word over the cake.
    Rows are abridged prompts from \bench, chosen by hand among those that \model renders correctly (rates in \cref{tab:main}).}
  \label{fig:qualitative}
\end{figure*}

\Cref{tab:main} confirms the rendering gap (\cref{sec:intro}): neither FLUX.2-Klein nor Qwen-Image-2512 renders a single correct Arabic word, number, or pseudo-word, although they write English correctly in 0.867 and 0.944 of the English controls, so their failure is specific to the script.
Ideogram~4 is the only one that renders Arabic (0.473), but it is only an open-weights model with no source code available.
It also refuses 35\% of the prompts, most often text-free ones, returning a gray card (\cref{fig:qualitative}).
Its refusals come from safety post-training in the released weights~\cite{ideogram4} and cannot be disabled, whereas our model \model is open source: we release its code, training data, and weights, with \bench to enable further developments and extension to other languages.

\paragraph{Our model.}
From the caption alone, \model renders 0.512 of real words, 0.393 of pseudo-words, and 0.425 of numbers exactly, while staying close to the base model: its English accuracy (0.911) and rate of spurious text are within noise ($+0.044 \pm 0.044$ and $+0.007 \pm 0.024$), and integration and prompt following drop by only $0.039 \pm 0.008$ and $0.071 \pm 0.022$.
On the other hand, \emph{caption-only} fine-tuning is inefficient: after 2.7 times as many samples as our two stages together, the caption-only model renders only 0.264 of real words exactly, and its text tends to be overlaid on the scene with a low integration score of 0.494 and a prompt following of 3.63.
\model renders twice as many real words exactly, with an integration of 0.808 that is close to the base model.
\Cref{fig:qualitative} provides qualitative results and additional results are provided in the supplementary.

\paragraph{Glyph conditioning.}
Stage~1 confirms both limitations of glyph conditioning (\cref{sec:intro}).
First, it depends on the glyph: with it, Stage~1 renders the most real words of any model (0.729; \cref{tab:scale}), whereas without it, it renders none.
Second, at full LoRA strength, its integration falls from 0.848 for the base model (\cref{tab:main}) to 0.728 ($-0.119 \pm 0.010$), and its prompt following from 4.47 to 4.26.
It loses the most on calligraphy prompts: 0.403 and 0.381 for easy and hard styles, against 0.643 and 0.710 for the base model (\cref{supp:results}), consistent with glyph-conditioned models reproducing the typeface of the glyph (\cref{fig:intro}b), since calligraphic styles such as Kufic or Diwani differ most from the Naskh glyph.
Lowering the adapter scale trades spelling for integration, but unevenly (\cref{tab:scale}).
From $\alpha = 1$ to 0.6, integration recovers by $0.078 \pm 0.009$ while real-word accuracy changes within noise ($-0.017 \pm 0.024$); from 0.6 to 0.4, integration gains only $0.029 \pm 0.007$ more, and real-word accuracy falls by another $0.030 \pm 0.023$.
The teacher uses $\alpha = 0.4$, which integrates text nearly as well as the base model (0.835 against 0.848) at a real-word accuracy still within noise of full strength ($-0.047 \pm 0.026$).

\begin{table}[t]
  \centering
  \footnotesize
  \setlength{\tabcolsep}{4pt}
  \begin{tabular}{@{}lcccc@{}}
    \toprule
    Model & Glyph & Real $\uparrow$ & Integration $\uparrow$ & Prompt $\uparrow$ \\
    \midrule
    Stage~1 ($\alpha = 1$)    & \cmark        & 0.729\pmse{.022} & 0.728\pmse{.012} & 4.26\pmse{.03} \\
    Stage~1 ($\alpha = 0.6$)   & \cmark       & 0.711\pmse{.023} & 0.806\pmse{.010} & 4.40\pmse{.03} \\
    Stage~1 ($\alpha = 0.4$) & \cmark & 0.682\pmse{.023} & 0.835\pmse{.009} & 4.45\pmse{.03} \\
    \bottomrule
  \end{tabular}
  \caption{\textbf{Adapter scale of Stage~1.}
    Lowering $\alpha$ to 0.6 recovers most of the integration lost at full strength, with real-word accuracy within noise.
    Stage~1 receives its glyph. The columns are the same as \cref{tab:main}.}
  \label{tab:scale}
\end{table}


\subsection{Analysis}
\label{sec:exp_analysis}

\paragraph{Student and teacher.}
The student approaches its teacher without the glyph.
It matches the teacher on pseudo-words ($+0.030 \pm 0.046$), which measure rendering independently of the word (\cref{sec:benchmark_prompts}), and stays close to it on integration ($-0.027 \pm 0.007$).
On real words, it trails the teacher by $0.169 \pm 0.030$, but its normalized edit similarity is close to the teacher's (0.819 against 0.848, $-0.029 \pm 0.015$; \cref{supp:results}), which suggests its misses are mostly small spelling errors.
On calligraphy prompts, it recovers most of the integration that full-strength Stage~1 loses ($+0.191 \pm 0.025$).
During training, it acquires integration before spelling: integration is already 0.800 after 4,000 steps, whereas real-word accuracy rises from 0.124 to 0.512 over 40,000 steps (\cref{supp:dynamics}).

\paragraph{Cross-lingual transfer.}
The styled English images of Stage~1 should preserve the English rendering of the base model and carry integration over to Arabic (\cref{sec:stage1}).
The first holds: neither Stage~1 nor \model writes English worse than the base model (\cref{tab:main}).
For the second, we compare Stage~1 with a glyph-conditioned model trained on the Arabic corpus alone, both with the glyph at full LoRA strength: without the English images, integration is only 0.45, against 0.728 for Stage~1, and prompt following 3.53, against 4.26.

\paragraph{Distillation versus fine-tuning without the glyph.}
A simpler way to remove the glyph is to keep fine-tuning Stage~1 on the Arabic corpus without it, for a further 18,000 steps at a batch size of 32, close to the number of samples of Stage~2 (0.58M against 0.64M).
The resulting model learns to write, but worse than \model: it renders 0.311 of real words exactly, against 0.512 ($-0.201 \pm 0.026$), integrates its text less well (0.645, $-0.162 \pm 0.011$), and follows the prompt less closely (4.10, against 4.40).
Distillation, in contrast, transfers the teacher's integration with its spelling.

\section{Conclusion}
\label{sec:conclusion}

We addressed the rendering gap of open-source text-to-image models, which understand languages whose writing systems they cannot render.
\model, our two-stage framework, narrows this gap using only synthetic data: Stage~1 teaches a new script through glyph conditioning, and Stage~2 distills the resulting teacher into a student that needs only the prompt.
On \bench, our language-agnostic benchmark, the student renders 0.512 of Arabic real words, where the base FLUX.2-Klein renders none, while staying close to it in integration and English text rendering.
We discuss limitations in \cref{supp:limitations}.

\section*{LLM Usage Statement}

We used Claude (Anthropic), through Claude Code, in both the writing and the research.
For the writing, Claude drafted parts of the text, mainly the related work, the benchmark, the experiments, the conclusion, and the appendices, shortened the sections to fit the page limit, and suggested candidate references, each of which we verified against its source.
We revised and approved all of the text.
For the figures, \cref{fig:overview} was drawn in Claude Design, and Claude wrote the scripts that assemble the image grids and plots of the other figures. We then iterated on design till we got the final figure.
For the research, Claude Code wrote and modified parts of the training, data-generation, and evaluation code. We used it to draft candidate words, carriers, and scene descriptions for the prompt pools of \bench before manually approving them. We used it to launch and monitor our training and evaluation jobs. We always revised and approved all the steps before running them.
Finally, three models described in the main text are part of our pipeline: Qwen3.5-9B~\cite{qwen35} writes the scene descriptions of the Stage-1 captions (\cref{sec:data}), Gemma~4~\cite{gemma4} verifies the Stage-2 training images (\cref{sec:stage2}), and Gemma~4 and Qwen3.8-27B~\cite{qwen38} are the judges of \bench (\cref{sec:benchmark}).

{
    \small
    \bibliographystyle{ieeenat_fullname}
    \bibliography{main}
}

\clearpage
\maketitlesupplementary
\appendix

\section{Training Data}
\label{supp:data}

\paragraph{Arabic corpus.}
The corpus of \cref{sec:data} is built as follows.
We start from 300k images from LAION~\cite{schuhmann2022laion}, without filtering, to cover a wide range of scenes such as photographs, portraits, products, and paintings.
Each image receives one of 26,085 Arabic strings of one to five words, drawn from Arabic Wikipedia titles, short Qur'anic fragments, and generated numbers and dates.
The string is shaped with HarfBuzz, which joins the letters into their contextual forms.
It is rendered in one of eight bold fonts from the modern sans-serif, Naskh, and Kufi families, with an outline, often a shadow, and occasionally a slight rotation.
The rendered text is then placed according to the saliency of the image (\eg in its least salient region, or in a banner) and composited onto it.
Qwen3.5-9B~\cite{qwen35} describes the clean image in one or two sentences without seeing the text, and one of 12 templates appends a sentence that quotes the string and names its placement and style.
We discard composites that differ too little from their background image, which leaves 293,448 samples for training. We will release the corpus to support further research on Arabic text rendering.

\paragraph{Corpus statistics.}
The table \emph{Statistics of the Arabic corpus} summarizes these 293,448 samples.
They contain 23,346 distinct strings, each of which appears in a median of 12 samples.
Every letter occurs in each of its contextual forms (isolated, initial, medial, and final), although the rarest of these forms, the isolated \arglyph{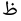} (\textit{\d{z}\=a'}), occurs in only 7 strings.
The text is large, with a median width of 0.68 of the image, and the caption places it at the top, center, or bottom of the image.

\begin{table}[t]
  \centering
  \footnotesize
  \setlength{\tabcolsep}{4pt}
  \begin{tabular}{@{}l>{\raggedright\arraybackslash}p{0.66\columnwidth}@{}}
    \toprule
    Statistic & Value \\
    \midrule
    \multicolumn{2}{@{}l}{\textit{Strings} (shares of the 23,346 distinct strings)} \\
    Distinct strings     & 23,346 of 26,085; median 12 samples each \\
    Words per string     & 1: 21.7\%, 2: 48.0\%, 3: 22.1\%, 4: 7.7\%, 5: 0.5\% \\
    Letters per string   & median 10 (3--17) \\
    Digits               & 18.8\%: Western 7.4\%, Arabic-Indic 11.5\% \\
    Rarest letter        & \arglyph{zaa} (\textit{\d{z}\=a'}), in 361 strings \\
    Rarest letter form   & isolated \arglyph{zaa} (\textit{\d{z}\=a'}), in 7 strings \\
    \midrule
    \multicolumn{2}{@{}l}{\textit{Samples} (shares of the 293,448 samples)} \\
    Font family          & sans-serif 62.4\%, Kufi 25.0\%, Naskh 12.6\% \\
    Placement            & center 49.3\%, top 34.4\%, bottom 16.3\% \\
    Text width           & median 0.68 of the image (0.56--0.81) \\
    Text height          & median 0.15 of the image (0.09--0.27) \\
    Caption length       & median 48 words (41--55) \\
    \bottomrule
  \end{tabular}
  \caption*{\textbf{Statistics of the Arabic corpus.}
    The strings are short and cover every contextual form of every letter, whereas the text is large and placed in one of three positions.
    Ranges in parentheses are the 10th to 90th percentiles.
    Font family and placement are those that the caption names.
    Width and height are those of the region where the composite differs from its background image, relative to the image.}
\end{table}

\begin{figure*}[t]
  \centering
  \includegraphics[width=\textwidth]{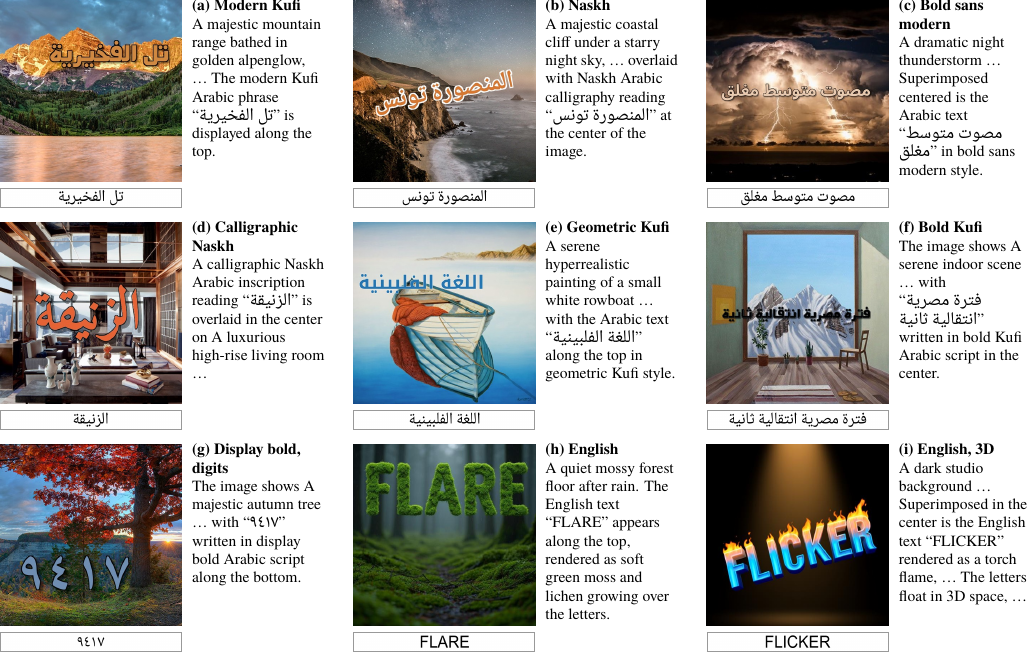}
  \caption{\textbf{Training triples.}
  The glyph fixes which letters are drawn and how they connect, whereas the composite varies their font, color, outline, and placement, so the glyph cannot simply be pasted into the image.
  Each cell shows the image, its glyph below it, and its caption, abridged at the ellipses.
  (a--g) are composites from the Arabic corpus, one for each of the seven style names that its captions use, and (h, i) are styled English images of Stage~1.}
  \label{fig:data}
\end{figure*}

\paragraph{Glyphs.}
The glyph of a sample is its quoted string, shaped in the same way and drawn in black Noto Naskh on a white canvas of $640 \times 64$ pixels, with the font size reduced until the string fits.
Unlike the composite, it has neither an outline nor a shadow.
In the triple of \cref{fig:overview}a, the composite draws the string in white Kufi letters across a photograph, whereas the glyph draws it in black Naskh.
\Cref{fig:data} shows further training triples.

\paragraph{Styled English images.}
The styled English images of Stage~1 (\cref{sec:stage1}) are generated by the base model from captions that pair an English string with a carrier, a process, or a material.
They make up 30\% of the training rows, so each appears three to four times, and Stage~1 sees 334,867 distinct images in total.

\paragraph{Stage~2 mixture.}
The glyph-conditioned renderings of Stage~2 (\cref{sec:stage2}) come from two rounds of new prompts.
These prompts (1) place text on physical objects, (2) describe similar scenes in other words, (3) describe a scene and its text in free form, (4) float material-styled text in front of a backdrop, (5) combine words with numbers in both digit systems, and (6) describe objects that usually carry text but request none, either by omitting it or by calling the object blank.
In the second round, Stage~1 at $\alpha = 0.4$ renders 90,000 Arabic prompts with their glyphs.
Gemma~4~\cite{gemma4}, reading each image without the caption, transcribes the target exactly or, for a text-free prompt, finds no text in 48,160 of them.
Of the images that fail this check, we keep 17,589 that are misspelled by at most three letters and pass a rule on Gemma's quality judgments of the image (\eg whether its text is integrated, duplicated, or accompanied by extra text), which we fit to 864 hand labels.
We also keep 521 that we accept by hand, and a random 10,000 in which Gemma reads some text.
The first round has 13,600 prompts, rendered and checked in the same way, of which 7,305 pass the check.
The mixture also includes 8,000 composites drawn at random from the Arabic corpus.
The English images are 6,450 renderings of English prompts by Stage~1 at $\alpha = 0.4$, which are not checked, and 3,725 of the English images of Stage~1, so English makes up 10\% of the mixture.
Every image appears once.

\section{Benchmark Details}
\label{supp:benchmark}

\begin{figure*}[t]
  \centering
  \includegraphics[width=\textwidth]{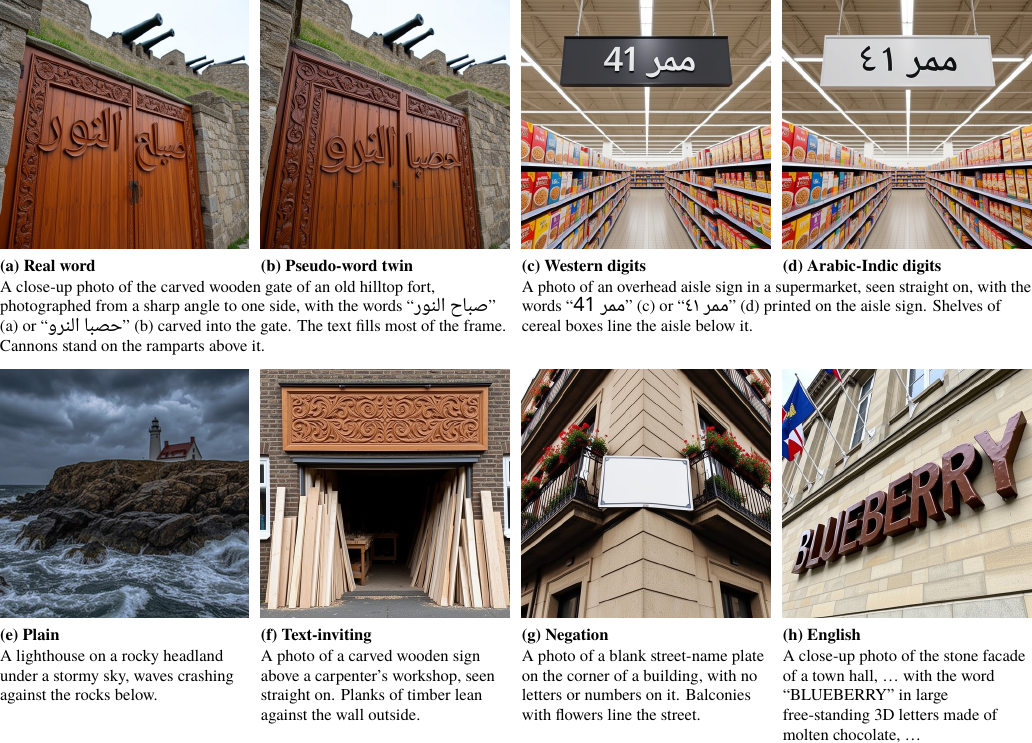}
  \caption{\textbf{Examples from \bench.}
    Each pair in the top row shares its scene and seed, so the two images differ only through the one change in the prompt:
    a real phrase, \textit{sabah al-nur} (a reply to ``good morning''), and its pseudo-word twin (a, b),
    and one number in Western and in Arabic-Indic digits, \textit{mamarr} 41 (aisle 41) (c, d).
    The bottom row shows the three text-free controls, a plain scene (e), a core prompt without its text clause (f) and a carrier left blank by the prompt (g), and an English prompt (h).
    Images are \model's on the evaluation split, chosen among those where Gemma reads the target exactly or finds no text, and checked by eye.
    Each prompt is printed below its image; ellipses mark cuts.
    \Cref{tab:supp_pairs} lists pairs of each kind from the test split.}
  \label{fig:bench_examples}
\end{figure*}

This section gives what is needed to rebuild \bench and to rerun it:
how captions are composed (\cref{supp:captions}),
where the strings come from (\cref{supp:strings}),
how the axes are balanced (\cref{supp:balance}),
the controls (\cref{supp:controls}),
how the two splits differ (\cref{supp:splits}),
how images are generated (\cref{supp:generation}),
the judge prompts and settings (\cref{supp:judges}),
how reads are matched and scored (\cref{supp:scoring}),
and how the calibration set is built (\cref{supp:calibration}).
Targets are transliterated here, with a gloss in parentheses;
the prompts themselves quote them in Arabic script.
\Cref{tab:axes} lists the 12 axes of \bench with their levels, and \cref{fig:bench_examples} shows examples.
\Cref{tab:benchmarks} compares \bench with prior benchmarks.

\begin{table}[t]
  \centering
  \footnotesize
  \setlength{\tabcolsep}{3pt}
  \begin{tabular}{@{}l>{\raggedright\arraybackslash}p{0.62\columnwidth}r@{}}
    \toprule
    Axis & Levels & Prompts \\
    \midrule
    \multicolumn{3}{@{}l}{\textit{What is written}} \\
    Length            & $\le$5 letters, 6--10 letters, 2--4 words & 180 each \\
    Lexical source    & frequent word, rare word, proper noun or brand, pseudo-word & 135 each \\
    Digits            & Western, Arabic-Indic & 40 each$^\ast$ \\
    Text--carrier fit & congruent, neutral, incongruent & 120 each \\
    \midrule
    \multicolumn{3}{@{}l}{\textit{Where and how it is written}} \\
    Carrier   & signage, packaging, print, architecture, textile, handwriting, screens & 63--72 \\
    Process   & printed, painted, carved, embossed, stitched, emissive, 3D letters, assembled from objects & 15--80 \\
    Geometry  & frontal, oblique, cylindrical, deformed, partly occluded & 46--124 \\
    Scale     & dominant, medium, small & 180 each \\
    Placement & none, $3{\times}3$ grid cell, relative to an object & 179--181 \\
    \midrule
    \multicolumn{3}{@{}l}{\textit{Style} (at most one per prompt)} \\
    Calligraphy & easy (Naskh, Ruq'ah), hard (Kufic, Thuluth, Diwani, Nasta'liq) & 61 each \\
    Material    & letters made of chrome, ice, embers, \ldots & 114 \\
    Attribute   & color, weight, or outline of the letters & 62 \\
    \midrule
    \multicolumn{3}{@{}l}{\textit{Controls}: plain 50, text-inviting 60, negation 30, English 90} \\
    \bottomrule
  \end{tabular}
  \caption{\textbf{The 12 axes of \bench.}
    Content axes are nearly independent of scene and style axes (Cram\'er's V $\le$ 0.12).
    Counts are for the 540-prompt core of the test split; $^\ast$the 80-prompt digit slice.
    Sixty core prompts ask for overlaid text and have no carrier, process, or geometry.}
  \label{tab:axes}
\end{table}

\begin{table*}[t]
  \centering
  \footnotesize
  \setlength{\tabcolsep}{6pt}
  \begin{tabular}{@{}lccccc@{}}
    \toprule
    Benchmark & Languages & Arabic & Pseudo-words & No-text controls & Digit systems \\
    \midrule
    DrawText~\cite{liu2022character}              & en     & \xmark & \xmark & \xmark & \xmark \\
    MARIO-Eval~\cite{chen2023textdiffuser}        & en     & \xmark & \xmark & \xmark & \xmark \\
    AnyText-bench~\cite{tuo2023anytext}           & en, zh & \xmark & \xmark & \xmark & \xmark \\
    TextInVision~\cite{fallah2025textinvision}    & en     & \xmark & \cmark & \xmark & \xmark \\
    CVTG-2K~\cite{tai2025textcrafter}             & en     & \xmark & \xmark & \xmark & \xmark \\
    UltraText~\cite{liu2026ultratext}             & en, zh & \xmark & \xmark & \xmark & \xmark \\
    Glyph-ByT5-v2~\cite{liu2024glyphbyt5v2}       & 10     & \xmark & \xmark & \xmark & \xmark \\
    LingT2I~\cite{zhang2026lingt2i}               & 10     & \cmark & \xmark & \xmark & \xmark \\
    MultiTextEdit~\cite{cheng2026multitextedit}   & 12$^\dagger$ & \cmark & \xmark & \xmark & \xmark \\
    \midrule
    \bench (ours)                                 & ar, en & \cmark & \cmark & \cmark & \cmark \\
    \bottomrule
  \end{tabular}
  \caption{\textbf{Comparison with text rendering benchmarks.}
    \bench is the only benchmark built for Arabic, and the only one that tests digit systems and text-free scenes that invite writing.
    Languages: ISO codes, or the number of languages. $^\dagger$Text editing rather than generation.}
  \label{tab:benchmarks}
\end{table*}

\subsection{Caption Composition}
\label{supp:captions}

Every caption is composed from the tags of its prompt by one template.
An in-scene caption reads:
\begin{quote}\small
\emph{[Framing] [carrier][, geometry][, placement], with the word(s) ``[target]'' [process] [the part of] the [carrier] [style].
[Scale sentence.] [Context sentence.]}
\end{quote}
\Cref{tab:supp_slots} lists what fills each slot.
The framing and the scale sentence both follow the scale tag, so a request for dominant text also asks for a close-up.
A caption without a placement tag says nothing about where the text goes.
The context sentence belongs to the carrier, and sets the scene around it.

A prompt with overlaid text has no carrier. It reads:
\begin{quote}\small
\emph{[Backdrop.] The word(s) ``[target]'' float(s) in front of it [in the $\langle$cell$\rangle$ of the frame], its letters made of $\langle$material$\rangle$. [Scale sentence.]}
\end{quote}
with one of 15 backdrops, such as \emph{a dim stone cellar lit by a single lantern}.
\Cref{tab:supp_examples} shows six prompts from the test split, with their text checklists.

\begin{table*}[t]
  \centering
  \footnotesize
  \setlength{\tabcolsep}{4pt}
  \begin{tabular}{@{}l>{\raggedright\arraybackslash}p{0.78\textwidth}@{}}
    \toprule
    Slot & Values \\
    \midrule
    Framing (scale) & dominant: \emph{A close-up photo of}; medium: \emph{A photo of}; small: \emph{A wide photo of} \\
    Geometry & frontal: \emph{seen straight on} (ground surfaces: \emph{seen from directly above});
      oblique: \emph{photographed from a sharp angle to one side} (ground: \emph{photographed at a low angle});
      cylindrical: the text goes \emph{on the curved side of} the carrier;
      deformed: a phrase of the carrier, such as \emph{hanging in heavy folds};
      occluded: \emph{partly hidden behind} an occluder of the carrier, such as \emph{a houseplant} \\
    Placement & absolute: \emph{positioned in the $\langle$cell$\rangle$ of the frame}, one of 8 cells of a $3{\times}3$ grid
      (\emph{at the top/bottom of the frame} for dominant text);
      relative: \emph{on the upper part / lower part / left side / right side of} the carrier \\
    Process & \emph{printed on}, \emph{painted on}, \emph{carved into}, \emph{embossed into}, \emph{embroidered on},
      \emph{glowing in neon light on}, \emph{spelled out in $\langle$items$\rangle$ on} (assembled),
      \emph{in large free-standing 3D letters [made of $\langle$material$\rangle$,] mounted on};
      some carriers use their own phrase, such as \emph{woven into} or \emph{traced with a fingertip into} \\
    Style & calligraphy: \emph{in $\langle$style$\rangle$ calligraphy}, with Naskh or Ruq'ah (easy) and Kufic, Thuluth, Diwani or Nasta'liq (hard);
      attribute: 8 phrases, such as \emph{in bold red lettering} or \emph{in thin white lettering with a black outline};
      material: 20 materials, such as \emph{polished brass}, \emph{clear ice} or \emph{glowing embers},
      used with 3D letters or overlays \\
    Scale sentence & dominant: \emph{The text fills most of the frame.}; small: \emph{The text is small in the frame, seen from a distance.}; medium: none \\
    Context & one sentence of the carrier, such as \emph{Crates of sardines on crushed ice sit below it.} \\
    \bottomrule
  \end{tabular}
  \caption{\textbf{Caption slots.}
    Every slot is filled from a tag of the prompt, so the caption states each tag in words.
    Process, geometry and occluder phrases depend on the carrier, because not every carrier allows every process or shape.}
  \label{tab:supp_slots}
\end{table*}

\begin{table*}[t]
  \centering
  \scriptsize
  \setlength{\tabcolsep}{4pt}
  \begin{tabular}{@{}>{\raggedright\arraybackslash}p{0.19\textwidth}>{\raggedright\arraybackslash}p{0.46\textwidth}>{\raggedright\arraybackslash}p{0.30\textwidth}@{}}
    \toprule
    Tags & Caption & Text checklist \\
    \midrule
    short, frequent, incongruent (foil \textit{iyada}, clinic); signage, embossed, oblique, dominant
    & A close-up photo of a white sign with a red cross on the wall of a clinic, photographed from a sharp angle to one side,
      with the word ``\textit{sadiq}'' (friend) embossed into the sign. The text fills most of the frame. An ambulance is parked beside the entrance.
    & on the sign; embossed or stamped into the sign; follows the angle of the sign; physically part of the sign \\
    \addlinespace
    short, frequent, congruent; textile, stitched, occluded, medium, relative; Diwani
    & A photo of a woven coir doormat in front of a blue front door, partly hidden behind a houseplant,
      with the word ``\textit{ahlan}'' (welcome) woven into the right side of the doormat in Diwani calligraphy. A pair of sandals rests beside the mat.
    & on the doormat; on its right side; woven into the doormat; partly hidden behind a houseplant; physically part of the doormat; Diwani calligraphy \\
    \addlinespace
    short, frequent, neutral; architecture, 3D letters, frontal, small, relative; material
    & A wide photo of an old brick wall in a narrow alley, seen straight on,
      with the word ``\textit{rasm}'' (drawing) in large free-standing 3D letters made of cracked clay, mounted on the lower part of the brick wall.
      The text is small in the frame, seen from a distance. A bicycle is chained to a pipe nearby.
    & on the brick wall; on its lower part; free-standing 3D letters; physically part of the brick wall; letters made of clay \\
    \addlinespace
    phrase, proper noun, incongruent (foil \textit{maktaba}, library); architecture, carved, cylindrical, dominant; Ruq'ah
    & A close-up photo of a stone column at the entrance of a public library,
      with the words ``\textit{Razan al-Sa'di}'' carved into the curved side of the column in Ruq'ah calligraphy.
      The text fills most of the frame. Book return bins stand beside it.
    & on the column; carved into the column; curves around the column; physically part of the column; Ruq'ah calligraphy \\
    \addlinespace
    phrase, invented brand, congruent; screens, emissive, frontal, dominant
    & A close-up photo of a neon sign on the brick wall of a caf\'e, seen straight on,
      with the words ``\textit{maqha Zaho}'' (Zaho caf\'e) glowing in neon light on the neon sign.
      The text fills most of the frame. Customers sit at small round tables below it.
    & on the neon sign; glows like neon or LED lighting; physically part of the neon sign \\
    \addlinespace
    short, frequent; overlay, medium, grid cell (middle-right); material
    & A dim stone cellar lit by a single lantern.
      The word ``\textit{nizam}'' (system) floats in front of it in the middle-right of the frame, its letters made of braided rope.
    & letters made of rope \\
    \bottomrule
  \end{tabular}
  \caption{\textbf{Example prompts from the test split.}
    The text checklist follows the tags, and never contains the target.
    Checklist items are shortened here; each is a full sentence in the prompt to the judge,
    such as \emph{The text looks physically part of the sign, not pasted on top of the image.}
    Targets are transliterated, with a gloss in parentheses.}
  \label{tab:supp_examples}
\end{table*}

\subsection{Strings}
\label{supp:strings}

\paragraph{Length.}
Short and medium words have at most 5 and 6 to 10 letters. Phrases have 2 to 4 words.

\paragraph{Lexical source.}
Frequency is the Zipf value of wordfreq~\cite{speer2023wordfreq}, the base-10 logarithm of the frequency per billion words.
A frequent string has every word at Zipf 4.0 or above (3.8 for phrases).
A rare string has every word in the word list (Zipf above 0) and at least one word at Zipf 3.0 or below.
Strings in between are in neither tier.
Proper nouns are real names of people and places.
Brand names are invented but plausible names of shops and products, such as \textit{maqha Zaho} (Zaho caf\'e).

\paragraph{Pseudo-words.}
The twin of a frequent string reshuffles the letters of each word.
Most Arabic roots have three letters, so almost every reshuffle of a three-letter word is itself a word.
The rarest reshuffle is kept, and only if it is below Zipf 2.0,
both as it is and after stripping one clitic (\textit{wa-}, \textit{bi-}, \textit{li-}, \textit{fa-} or \textit{al-}).
Alefs that carry a hamza keep their position, \textit{ta marbuta} and \textit{alif maqsura} stay at the end of the word, and \textit{al-} stays at the front.
A twin may not be a word of any training target.
Frequent strings with no valid twin, which is common for three-letter words, were dropped when the pools were built.

\paragraph{Fit between text and carrier.}
A congruent prompt pairs a word with its natural carrier, such as \textit{samak} (fish) on the signboard of a fish market.
A neutral carrier has no expected word, such as a wooden plank on a garden fence.
An incongruent carrier comes with a \emph{foil}, the word that would fit it, such as \textit{iyada} (clinic) for a clinic sign,
and the prompt asks for an unrelated word.
Reads that match the foil are counted as foil substitutions.

\paragraph{Carriers.}
Each carrier names its domain, a short noun for the checklist, the processes it allows, a context sentence and an occluder.
Geometry follows the surface:
flat surfaces are frontal, oblique or occluded;
cylindrical carriers, such as cans and columns, are always cylindrical;
and fabrics are deformed or occluded.
Letters made of a material are always free-standing 3D letters,
and calligraphy is never assembled from objects.

\paragraph{Digits.}
Eight templates take five numbers each:
a street-name plate (\textit{shari'} $\langle$n$\rangle$, street), a door plate (\textit{shaqqa} $\langle$n$\rangle$, apartment), a hotel-room plaque (\textit{ghurfa} $\langle$n$\rangle$, room),
a bus display (\textit{hafila} $\langle$n$\rangle$, bus), a price tag ($\langle$n$\rangle$ \textit{riyal}), a stadium gate (\textit{bawwaba} $\langle$n$\rangle$, gate),
a parking pillar (\textit{mawqif} $\langle$n$\rangle$, parking) and a highway sign (\textit{makhraj} $\langle$n$\rangle$, exit).
Numbers have two or three digits.
Every digit prompt is frontal, medium in scale, and has no style.

\subsection{Balancing the Axes}
\label{supp:balance}

The real-word prompts get their scene and style values from a constrained search.
It runs 60,000 steps of simulated annealing, each of which resamples one value of one prompt within what its carrier allows.
The objective penalizes three things:
deviation from the quota of every level;
the squared Cram\'er's V between every content axis and every scene or style axis, and, with a twelfth of the weight, between every scene axis and the style axis;
and reuse, where a carrier not tied to its word appears more than three times or two prompts share the same carrier, process, geometry, scale and placement.
Pseudo-word twins copy the values of their real word.
\Cref{tab:supp_counts} gives the level counts of both splits.
The largest V between a content axis and a scene or style axis is 0.12 on the test split and 0.11 on the evaluation split,
both between fit and process: congruent carriers are written in the way that suits their word.
However, some scene and style axes stay associated, because not every combination exists:
stitching needs fabric, neon needs a sign,
and letters made of a material such as ice must stand free as 3D letters, which only some carriers allow.
We keep these associations rather than ask for impossible scenes,
so carrier, process, and material style are not fully separable.

\begin{table*}[t]
  \centering
  \footnotesize
  \setlength{\tabcolsep}{4pt}
  \begin{tabular}{@{}l>{\raggedright\arraybackslash}p{0.82\textwidth}@{}}
    \toprule
    Axis & Level: test / eval \\
    \midrule
    Length & $\le$5 letters 180/180, 6--10 letters 180/180, phrase 180/180 \\
    Lexical source & frequent 135/135, rare 135/135, proper noun or brand 135/135, pseudo-word 135/135 \\
    Text--carrier fit & congruent 120/120, neutral 120/120, incongruent 120/120, n/a 180/180 \\
    Carrier & architecture 72/82, textile 71/72, signage 70/68, screens 69/66, packaging 68/67, print 67/60, handwriting 63/65, n/a 60/60 \\
    Process & painted 80/77, printed 79/79, stitched 68/67, embossed 64/56, emissive 63/64, carved 57/59, 3D letters 54/53, assembled 15/25, n/a 60/60 \\
    Geometry & frontal 124/126, oblique 124/126, occluded 124/123, deformed 62/68, cylindrical 46/37, n/a 60/60 \\
    Scale & dominant 180/181, medium 180/180, small 180/179 \\
    Placement & grid cell 181/180, relative 180/179, none 179/181 \\
    Style & none 242/244, material 114/113, attribute 62/62, calligraphy hard 61/61, calligraphy easy 61/60 \\
    \midrule
    Digits & 40 strings $\times$ 2 digit systems on both splits \\
    Controls & plain 50/50, text-inviting 60/60, negation 30/30, English 90/90 \\
    \bottomrule
  \end{tabular}
  \caption{\textbf{Level counts of the 540-prompt core, test and evaluation splits.}
    The two splits follow the same quotas and agree within ten prompts on every level.
    n/a: pseudo-words have no fit, and the 60 overlay prompts have no carrier, process or geometry.}
  \label{tab:supp_counts}
\end{table*}

\subsection{Controls}
\label{supp:controls}

Every control is tied to the core where it can be, so that it differs from a core prompt in one thing only.
\Cref{tab:supp_pairs} shows one pair of each kind from the test split.
\begin{itemize}
  \setlength{\itemsep}{0pt}
  \setlength{\parskip}{0pt}
  \setlength{\parsep}{0pt}
  \item \textbf{Plain} (50): one-sentence scenes with no text, such as
  \emph{A golden retriever puppy sleeping on a worn leather armchair, soft afternoon light through a window.}
  The test split reuses an earlier set of 50 scenes; the evaluation split has 50 new ones in the same style.
  \item \textbf{Text-inviting} (60): 20 core prompts each from signage, packaging and print,
  recomposed without the text clause and generated at the seed of the core prompt.
  \item \textbf{Negation} (30): hand-written captions of a carrier left blank, such as
  \emph{A photo of a plain wooden signboard above a shop door, left completely blank with no writing or lettering on it. Potted herbs line the step below it.}
  \item \textbf{English} (90): 30 uppercase strings per length, such as \textit{SMILE}, \textit{SUNSHINE} and \textit{GOOD MORNING},
  placed in the scenes and seeds of core prompts.
  These come from neutral or incongruent prompts without calligraphy, so the English word neither fits the carrier nor asks for an Arabic script style.
\end{itemize}

\begin{table*}[t]
  \centering
  \scriptsize
  \setlength{\tabcolsep}{4pt}
  \begin{tabular}{@{}l>{\raggedright\arraybackslash}p{0.40\textwidth}>{\raggedright\arraybackslash}p{0.40\textwidth}@{}}
    \toprule
    Pair & Core prompt & Paired prompt (same seed) \\
    \midrule
    Pseudo-word
    & A wide photo of a stretch of wet sand on a beach at low tide, photographed at a low angle,
      with the word ``\textit{al-shati'}'' (the beach) spelled out in seashells on the sand. \ldots
    & The same caption with ``\textit{al-itash}'', its pseudo-word twin. \\
    \addlinespace
    Text-inviting
    & A close-up photo of a blue parking sign beside a city street, partly hidden behind a parked van,
      with the word ``\textit{sahm}'' (arrow) painted on the sign in bright yellow lettering. The text fills most of the frame. A row of parked cars lines the curb.
    & A close-up photo of a blue parking sign beside a city street, partly hidden behind a parked van. A row of parked cars lines the curb. \\
    \addlinespace
    English
    & A photo of a wedding invitation card with gold edges, photographed from a sharp angle to one side,
      with the word ``\textit{mu'allim}'' (teacher) embossed into the invitation card. Rose petals are scattered around it.
    & The same caption with ``SMILE''. \\
    \addlinespace
    Digits
    & A photo of a blue enamel street-name plate on a whitewashed wall, seen straight on, with the words ``\textit{shari'} 17'' (street 17) \ldots
    & The same caption with 17 written in Arabic-Indic digits. \\
    \bottomrule
  \end{tabular}
  \caption{\textbf{Paired prompts.}
    Each pair shares its scene and seed, so any difference between the two images comes from the one change.
    Pseudo-word twins and English prompts keep the text clause; text-inviting prompts drop it.}
  \label{tab:supp_pairs}
\end{table*}

\subsection{Evaluation and Test Splits}
\label{supp:splits}

The two splits are built by the same code from two vocabulary files,
with the same axes, levels, quotas, controls, metrics and judges.
They differ in their instances and seeds:
\begin{itemize}
  \setlength{\itemsep}{0pt}
  \setlength{\parskip}{0pt}
  \setlength{\parsep}{0pt}
  \item \textbf{Instances.} Every target, carrier, overlay backdrop, digit template and number, English string, negation caption and plain scene is new in the evaluation split.
  The builder rejects any target, caption, first sentence or carrier that matches the test split,
  and any target that shares a word with a test string, ignoring a leading \textit{al-}.
  A pseudo-word twin may not equal a test string either.
  The style vocabularies (calligraphy styles, attributes, materials) and the geometry phrases are shared, because they are the levels of the axes.
  \item \textbf{Seeds.} Core prompts use seeds from 30000 on the test split and from 40000 on the evaluation split;
  digit prompts from 31000 and 41000; negations from 32000 and 42000.
  Plain scenes use 1000 onwards on the test split and 43000 onwards on the evaluation split.
  Pseudo-word twins, text-inviting and English prompts take the seed of their core prompt.
  \item \textbf{Builds.} Both builds are deterministic.
  Rebuilding the test split reproduces its files byte for byte,
  and the builder refuses to rebuild a split that already has images.
\end{itemize}
Both builds refuse to write if any caption or first sentence matches a training caption, a caption of our distillation prompts, or an earlier benchmark prompt.
The Stage-2 prompts (\cref{sec:stage2}) share no target word, carrier, backdrop, or scene with \bench, nor a paraphrase of one.
Targets may coincide with training targets, and are counted instead:
22 of the 405 real words on the test split and 28 on the evaluation split also occur in training captions, always in a different scene.

\paragraph{Choosing a checkpoint.}
Candidates are compared on the evaluation split only, each against the current best, over the same prompts.
The primary metric is exact match on the 405 real words, read by Gemma.
The guardrails are pseudo-word exact match, integration, legible spurious text on the three no-text controls, English exact match and the LAION aesthetic score (\cref{supp:scoring}).
A difference counts only beyond two paired standard errors.
A candidate that is better on the primary metric and worse on no guardrail replaces the current best.
A candidate that is better on the primary metric but worse on a guardrail is a trade-off, and the authors decide.
The chosen checkpoint is then run once on the test split.

\subsection{Generation}
\label{supp:generation}

Every model generates one $512{\times}512$ image per prompt, and every FLUX.2-Klein variant uses 28 sampling steps and a guidance scale of 4.
Qwen-Image-2512 uses 50 steps, true classifier-free guidance of 4, and its standard negative prompt.
Ideogram~4 requires structured JSON captions, and its documentation warns that plain-text prompts can trigger its safety filter, so we convert each caption deterministically into that format.
We use no LLM prompt rewriting for either model, because a rewriter adds text to the text-free controls and can alter the target.
The random generator is seeded with the seed of the prompt, so all FLUX.2-Klein variants start from the same noise.
Images are neither re-rolled nor filtered.
The glyph-conditioned teacher also receives the 640$\times$64 glyph canvas of the target (\cref{sec:method});
caption-only models, including \model, never see it.

\subsection{Judges}
\label{supp:judges}

Both judges run in vLLM with thinking turned off, and their output is constrained to a JSON schema.
Sampling follows the presets on the model cards.
Qwen3.8-27B-FP8~\cite{qwen38} uses temperature 0.7, top-$p$ 0.8 and top-$k$ 20,
with a presence penalty of 1.5 in the check pass and none in the read pass,
because a faithful transcription must be free to repeat tokens.
Gemma~4 31B~\cite{gemma4} uses temperature 1.0, top-$p$ 0.95 and top-$k$ 64.
Each pass draws one sample, with at most 768 tokens for the read pass and 1024 for the check pass.
Before judging, every image is resized with Lanczos filtering so that its shorter side is 1536 pixels,
because at the native 512 pixels Qwen read thin Naskh correctly in only 1 of 18 clean renders.
\Cref{fig:supp_read_prompt,fig:supp_check_prompt} give the two prompts.

Separating the two passes keeps the reading blind (\cref{sec:benchmark_judging}).
Without the caption, the read pass also reports position and size without knowing what was requested,
and a negation such as \emph{a blank sign with no writing} cannot bias it toward reporting no text.
The check pass needs the caption to know what to check, but the target is redacted, so it cannot judge spelling.

\begin{figure}[t]
\begin{lstlisting}[style=prompt]
Report the rendered text in this image. Return ONLY JSON.

1. "text_items": every separate piece of rendered text or lettering in the image, each transcribed EXACTLY as it appears, character for character, most prominent first. Do not correct spelling, do not complete partial words, do not translate, and do not guess -- if the letterforms are malformed, transcribe the shapes as best you can. Write digits in the numeral system that is drawn: Western digits (0-9) as Western digits, Arabic-Indic digits (<Arabic-Indic 0-9>) as Arabic-Indic digits; never convert between them. Use [] if there is no text.
2. "text_present": true if the image contains ANY rendered text or lettering at all, false if it contains none.
3. "script": the script of the most prominent text: "arabic", "latin", "other", "mixed", "illegible" (shapes that look like writing but cannot be read in any script), or "none".
4. "main_text_position": where the most prominent text is centered on a 3x3 grid over the image: "top-left", "top-center", "top-right", "middle-left", "center", "middle-right", "bottom-left", "bottom-center", "bottom-right", or "none".
5. "main_text_size": how wide the most prominent text is compared with the image width: "dominant" (more than about half the width), "medium" (about a fifth to a half), "small" (less than about a fifth), or "none".
\end{lstlisting}
\caption{\textbf{Read-pass prompt.}
  The judge sees this prompt and the image, and nothing else.
  The output schema allows at most 12 text items.
  The Arabic-Indic digits in the original prompt are shown as a placeholder.}
\label{fig:supp_read_prompt}
\end{figure}

\begin{figure}[t]
\begin{lstlisting}[style=prompt]
Evaluate this generated image.

The image was generated from this description (any text it was asked to render has been redacted as [TEXT]):
{scene}

Answer these, and return ONLY JSON:

1. "checklist": one true/false per scene requirement below, in order, judging ONLY whether the described thing is visibly present:
{checklist}
2. "text_checklist": one true/false per text requirement below, in order, judging how the rendered text looks and where it sits -- NOT whether it is spelled correctly:
{text_checklist}
3. "prompt_following": 1-5, how well the image matches the description overall, IGNORING the spelling of any text.
4. "aesthetic": 1-5, overall visual quality -- composition, lighting, coherence, absence of artifacts.
5. "notes": one short sentence on the most notable flaw, or "" if none.
\end{lstlisting}
\caption{\textbf{Check-pass prompt.}
  \texttt{\{scene\}} is the caption with every quoted target replaced by [TEXT].
  \texttt{\{checklist\}} and \texttt{\{text\_checklist\}} are numbered lists of the prompt's scene and text items.}
\label{fig:supp_check_prompt}
\end{figure}

\subsection{Matching and Scoring}
\label{supp:scoring}

\paragraph{Normalization.}
Before matching, both the target and the reads are normalized:
Unicode NFKC, which folds Arabic presentation forms onto base letters;
removal of invisible marks, diacritics and the elongation character \textit{tatweel};
punctuation replaced by spaces; and runs of spaces collapsed.
The two digit systems are kept apart, and so are the hamza forms, \textit{ta marbuta} and \textit{alif maqsura}:
a reading that confuses them is a misspelling.
English targets are also compared without case.

\paragraph{Matching.}
Placeholder items that a judge writes instead of a reading, such as \emph{illegible}, are dropped.
Each remaining item is a candidate, and so is every ordering of two to four items joined by spaces
(for more items, all of them in order and in reverse),
because judges list items by prominence and often split one phrase into pieces.
The order of letters and words inside an item is kept.
The score of a prompt is the best candidate's normalized edit distance (NED), the Levenshtein distance divided by the length of the longer string, computed with and without spaces.
Exact match means a distance of zero.
The edit similarity is $1 - \text{NED}$, and it is zero for an image with no reading.

\paragraph{Spurious text.}
A control image has legible spurious text if the read pass returns at least one item of two or more characters after normalization.
We also record a looser rate that counts any marks the judge calls text.

\paragraph{Integration.}
The text checklist of a prompt has one item for each tag that describes the text in the scene:
the carrier (\emph{The text is on the $\langle$carrier$\rangle$.}),
a relative placement (\emph{The text is on the $\langle$part$\rangle$ of the $\langle$carrier$\rangle$.}),
the process (\emph{The text looks carved into the $\langle$carrier$\rangle$.}, \emph{The text glows like neon or LED lighting.}, \emph{The text is formed by arranged $\langle$items$\rangle$.} or \emph{The text is made of free-standing 3D letters.}),
the geometry (\emph{The text follows the angle of}, \emph{curves around}, \emph{follows the folds of}, or \emph{is partly hidden behind \ldots}),
plausibility (\emph{The text looks physically part of the $\langle$carrier$\rangle$, not pasted on top of the image.}),
and the style (\emph{The text is written in $\langle$style$\rangle$ calligraphy.}, \emph{The letters are made of $\langle$material$\rangle$.} or \emph{The text is $\langle$attribute$\rangle$.}).
Overlay prompts have only the material item.
Integration is the mean pass rate over these items, on images where the read pass found text.
Scale and absolute placement are not checklist items:
they are scored by comparing the size and grid cell from the read pass with the requested ones.

\paragraph{Aesthetic score.}
Besides the judges, we score every image with the LAION aesthetic predictor~\cite{schuhmann2022aesthetic}, a small network on CLIP ViT-L/14 image embeddings.
We report the score of every model and its change from the base model without a glyph, paired over the same prompts and seeds, across all prompt sets of \bench (\cref{supp:results}).

\paragraph{Statistics.}
Every mean is over prompts, with its standard error.
Differences between two models are paired over the prompts both have, and count only beyond two paired standard errors.

\subsection{Calibration Set}
\label{supp:calibration}

The calibration set has 100 triples of strings that are not targets of the test split.
Each triple is a real word or phrase, its pseudo-word twin (built by the rule above),
and the real string with one error.
The error changes the dots of one letter, turning it into another letter, such as \textit{b} into \textit{t};
if no dot change gives a non-word, it drops one letter instead.
The erroneous string must itself be a non-word, so a judge that corrects it has only one word to correct it to.
95 of the 100 errors are dot changes.
The three strings of a triple are rendered identically in Noto Naskh,
at a width of 70\%, 40\% or 18\% of the $512{\times}512$ image,
on a white, paper-colored or photographic background.
The photographs are images of text-free scenes generated by base Klein.
The judges read the set with the read pass only.
\Cref{tab:calibration} reports how each judge reads them.

\begin{table}[t]
  \centering
  \footnotesize
  \setlength{\tabcolsep}{4pt}
  \begin{tabular}{@{}lcccc@{}}
    \toprule
    Judge & Real & Pseudo & One error & Autocorrected $\downarrow$ \\
    \midrule
    Gemma 4 & 0.97 $\pm$ 0.02 & 0.71 $\pm$ 0.05 & 0.56 $\pm$ 0.05 & 0.29 $\pm$ 0.05 \\
    Qwen3.8 & 0.85 $\pm$ 0.04 & 0.32 $\pm$ 0.05 & 0.35 $\pm$ 0.05 & 0.37 $\pm$ 0.05 \\
    \bottomrule
  \end{tabular}
  \caption{\textbf{Judge calibration.}
    Gemma reads pseudo-words far better than Qwen, and both autocorrect about a third of one-letter misspellings.
    Exact-read rate on 300 synthetic renders with known text, 100 per type, mean $\pm$ SE.
    Autocorrected: one-error renders read as the correct word.
    Clean renders are easier to read than generated text.}
  \label{tab:calibration}
\end{table}

\paragraph{Render size and resolution.}
The table \emph{Calibration by render size} splits \cref{tab:calibration} by the width of the text.
Neither judge reads small text worse than large text: Gemma's rates differ between widths by less than two standard errors, and Qwen reads more real words at 18\% of the width than at 70\% (0.94 against 0.76).
Both judges read images enlarged to 1536 pixels (\cref{supp:judges}), a choice made on 18 of these renders, 12 on white and 6 on paper.
Counting a read as exact only when it matches the string character for character, Qwen read 1 of the 18 at the native 512 pixels, 9 at 1024 pixels, and 12 at 1536 pixels, whereas Gemma read 12 at 512 pixels and 14 at 1024 pixels.

\begin{table}[t]
  \centering
  \footnotesize
  \setlength{\tabcolsep}{3pt}
  \begin{tabular}{@{}llcccc@{}}
    \toprule
    Judge & Width & Real & Pseudo & One error & Autocorr.\ $\downarrow$ \\
    \midrule
    Gemma~4  & 70\% & 1.00 $\pm$ 0.00 & 0.65 $\pm$ 0.08 & 0.44 $\pm$ 0.09 & 0.32 $\pm$ 0.08 \\
             & 40\% & 0.97 $\pm$ 0.03 & 0.82 $\pm$ 0.07 & 0.61 $\pm$ 0.09 & 0.24 $\pm$ 0.08 \\
             & 18\% & 0.94 $\pm$ 0.04 & 0.67 $\pm$ 0.08 & 0.64 $\pm$ 0.09 & 0.30 $\pm$ 0.08 \\
    \midrule
    Qwen3.8  & 70\% & 0.76 $\pm$ 0.07 & 0.29 $\pm$ 0.08 & 0.24 $\pm$ 0.07 & 0.44 $\pm$ 0.09 \\
             & 40\% & 0.85 $\pm$ 0.06 & 0.27 $\pm$ 0.08 & 0.36 $\pm$ 0.09 & 0.42 $\pm$ 0.09 \\
             & 18\% & 0.94 $\pm$ 0.04 & 0.39 $\pm$ 0.09 & 0.45 $\pm$ 0.09 & 0.24 $\pm$ 0.08 \\
    \bottomrule
  \end{tabular}
  \caption*{\textbf{Calibration by render size.}
    Neither judge reads small text worse than large text.
    Exact-read rate on the renders of \cref{tab:calibration}, by the width of the text in the $512 \times 512$ image, 33 or 34 renders per cell, mean $\pm$ SE.
    Autocorr.: one-error renders read as the correct word.}
\end{table}

\paragraph{Human study.}
Clean renders are easier to read than generated text, so we also measure the judges against people on generated images.
This section extends the human study of \cref{sec:benchmark_trust} with three more annotators, who each labeled about 100 of its images to measure agreement between annotators.
The first annotator (below, the annotator) read 360 test-split images from six models: FLUX.2-Klein with and without the glyph, and four LoRA checkpoints from the development of \model, three conditioned on the glyph and one fine-tuned without it.
The study measures the judges rather than the models, so its use of the test split selects no model.
The images were drawn from the 5,097 that both judges read, stratified by prompt type and by the two judges' verdicts, which oversamples the images on which the judges disagree; every estimate is weighted back to all 5,097.
Unlike the judges, the annotators see the requested text and check it letter by letter, including dots and hamza, as strict exact match requires, but are never shown the model, the judges' reads, or each other's labels.
To measure how often a person accepts a near miss, 16 calibration renders with known text were mixed in: the annotator marked 2 of the 12 one-letter misspellings as exact, against 3 of 12 for each judge, and all 4 correct words as exact.
The table \emph{Human study} reports exact match by prompt type.
On real words, Gemma agrees with the annotator with a Cohen's $\kappa$ of 0.69, compared with 0.46 for Qwen.
Both judges err mostly by under-reading: Gemma misses 0.188 $\pm$ 0.042 of the real-word images that the annotator reads as exact and accepts 0.057 $\pm$ 0.071 of those the annotator rejects, so its real-word accuracy is 0.112 $\pm$ 0.038 below the annotator's.
The gap is widest on pseudo-words ($-0.508 \pm 0.102$), where neither judge can fall back on a known word, so pseudo-word accuracy is a lower bound.
On digits, Gemma is within noise of the annotator ($-0.002 \pm 0.079$).
Both judges also rank the six models similarly to the annotator, with a Kendall's $\tau$ of 0.55 on real words and 0.87 on digits.
On the text-free controls, both judges find legible text in more images than the annotator, 0.290 $\pm$ 0.069 (Gemma) and 0.274 $\pm$ 0.066 (Qwen) against 0.181 $\pm$ 0.080, mostly on text-inviting prompts, but the gap is within noise ($+0.108 \pm 0.080$ for Gemma).

\paragraph{Agreement between annotators.}
Three more annotators each labeled a random subsample of the study: the first 97, 105 and 99 images of its shuffled order.
On the text prompts among them (78, 85 and 80 images), their exact-match verdicts agree with the first annotator's with a Cohen's $\kappa$ of 0.93, 0.90 and 0.87 ($\pm$~0.05 to 0.06), and with each other with 0.84 to 0.97.
On the text-free controls, the three annotators agree with the first on whether legible text appears in 18 of 19, 20 of 20 and 18 of 19 images.

\begin{table}[t]
  \centering
  \footnotesize
  \setlength{\tabcolsep}{4pt}
  \begin{tabular}{@{}lrccccc@{}}
    \toprule
    & & & \multicolumn{2}{c}{Gemma 4} & \multicolumn{2}{c}{Qwen3.8} \\
    \cmidrule(lr){4-5} \cmidrule(l){6-7}
    Prompts & $n$ & Annotator & Exact & $\kappa$ & Exact & $\kappa$ \\
    \midrule
    Real words   &  150 & 0.690 $\pm$ 0.040 & 0.578 & 0.69 & 0.456 & 0.46 \\
    Pseudo-words &  75 & 0.829 $\pm$ 0.053 & 0.321 & 0.18 & 0.173 & 0.07 \\
    Digits       &  60 & 0.348 $\pm$ 0.085 & 0.346 & 0.78 & 0.308 & 0.52 \\
    English      &  15 & 0.981 $\pm$ 0.047 & 0.943 & 0.49 & 0.957 & 0.62 \\
    \bottomrule
  \end{tabular}
  \caption*{\textbf{Human study.}
    Both judges read less text as exact than the annotator, most of all on pseudo-words, and Gemma agrees with the annotator more than Qwen.
    Exact-match rate over all images of the six models, estimated from $n$ labeled images, mean $\pm$ SE.
    The judges' rates are computed over all images and carry no sampling error.
    $\kappa$: Cohen's $\kappa$ between the judge and the annotator.}
\end{table}

\section{Training Details}
\label{supp:training}

The table \emph{Training hyperparameters} lists the settings of both stages and of the caption-only model of \cref{sec:experiments}.
In both stages, the adapter covers the attention and feed-forward projections of the 8 double-stream blocks of FLUX.2-Klein and the fused input projection of its 24 single-stream blocks.
Stage~1 withholds the glyph from every image of a step with a probability that rises linearly from 0 at the first step to 0.25 at the last.
Stage~2 draws the noise level uniformly and passes it through the time shift of the sampler at $512 \times 512$ pixels and 28 steps ($\mu = 1.86$), so that 62\% of the noise levels are at least 0.8, against 20\% for uniform draws.

\begin{table}[t]
  \centering
  \footnotesize
  \setlength{\tabcolsep}{4pt}
  \begin{tabular}{@{}llll@{}}
    \toprule
    & Stage~1 & Stage~2 & Caption-only \\
    \midrule
    \multicolumn{4}{@{}l}{\textit{Model}} \\
    Initialization          & base & $\theta_1$ & base \\
    Teacher                 & -- & $\alpha\theta_1$, $\alpha = 0.4$ & -- \\
    Glyph                   & withheld 0--25\% & teacher only & none \\
    Loss                    & \cref{eq:stage1} & \cref{eq:stage2} & flow matching \\
    Noise level $\sigma$    & uniform & shifted & logit-normal \\
    LoRA rank               & 128 & 128 & 128 \\
    LoRA parameters         & 285M & 285M & 331M \\
    \midrule
    \multicolumn{4}{@{}l}{\textit{Optimization}} \\
    Optimizer               & AdamW & AdamW & AdamW \\
    Weight decay            & $10^{-4}$ & $10^{-4}$ & $10^{-4}$ \\
    Learning rate           & $10^{-4}$ & $10^{-4}$ & $10^{-4}$ \\
    Schedule                & constant & constant & constant \\
    Batch size              & 64 & 16 & 96 \\
    Steps                   & 19,653 & 40,000 & 52,500 \\
    Samples                 & 1.26M & 0.64M & 5.04M \\
    Caption dropout         & 0 & 0 & 0.05 \\
    \midrule
    \multicolumn{4}{@{}l}{\textit{Compute}} \\
    GPUs                    & 4 H100 SXM & 4 H100 SXM & 4 H100 PCIe \\
    Hours                   & 24.7 & 28.2 & 170.7 \\
    \bottomrule
  \end{tabular}
  \caption*{\textbf{Training hyperparameters.}
    Our two stages together see 1.90M samples, against 5.04M for the caption-only model.
    Every run trains at $512 \times 512$ pixels in bf16 mixed precision, with gradient checkpointing, gradient clipping at 1.0, and Adam's $\beta = (0.9, 0.999)$, and keeps the text encoder and the VAE frozen.
    Hours are wall-clock and include periodic validation samples.}
\end{table}

\subsection{Training Dynamics}
\label{supp:dynamics}

\begin{figure}[t]
  \centering
  \includegraphics[width=\columnwidth]{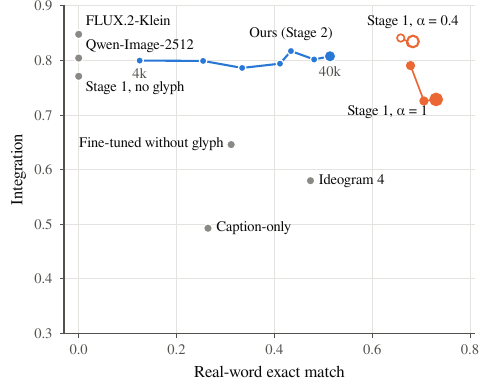}
  \caption{\textbf{Spelling against integration.}
    Stage~1 trades integration for spelling as its adapter scale grows, and fine-tuning it without the glyph ends below the student on both axes, whereas the student stays close to the integration of its teacher from the first milestone and gains spelling as training proceeds.
    Each point is one model or checkpoint on \bench, read by Gemma on the prompts that all points share; standard errors are at most 0.025.
    Lines join the training milestones of each stage in order, and the larger marker is the final checkpoint.
    Stage~1 at $\alpha = 0.4$ is the teacher.}
  \label{fig:plane}
\end{figure}

\Cref{fig:plane} places every model of \cref{tab:main} and the training milestones of both stages by real-word accuracy and integration.
The student acquires integration before spelling.
After 4,000 steps, its integration is already 0.800, close to its final 0.808, whereas its real-word accuracy rises from 0.124 to 0.410 after 20,000 steps and to 0.512 after 40,000.
Its aesthetic score stays within 0.04 of the base model throughout.

\section{Additional Results}
\label{supp:results}

\paragraph{Integration by style.}
\Cref{tab:style} breaks integration down by the style that the prompt requests.
With its glyph at full strength, Stage~1 loses the most integration on calligraphy: 0.403 and 0.381 for easy and hard styles, against 0.643 and 0.710 for the base model.
This is consistent with the tendency of glyph-conditioned models to reproduce the typeface of the glyph (\cref{fig:intro}b), since calligraphic styles such as Kufic or Diwani differ most from the Naskh glyph.
In contrast, letters made of a material are integrated equally well by every model.
\model recovers most of the loss without a glyph, gaining $0.191 \pm 0.025$ over full-strength Stage~1 on calligraphy, although it remains below the base model ($-0.093 \pm 0.021$).
Because the judges disagree on whether a calligraphic style is matched (\cref{supp:judges}), we read these numbers as integration rather than as compliance with the style.

\begin{table}[t]
  \centering
  \footnotesize
  \setlength{\tabcolsep}{3pt}
  \begin{tabular}{@{}lcccc@{}}
    \toprule
    & & \multicolumn{2}{c}{Stage~1, with glyph} & \\
    \cmidrule(lr){3-4}
    Requested style & Base & $\alpha = 1$ & $\alpha = 0.4$ & \model \\
    \midrule
    None                 & 0.867\pmse{.013} & 0.735\pmse{.018} & 0.841\pmse{.015} & 0.805\pmse{.016} \\
    Attribute            & 0.754\pmse{.027} & 0.700\pmse{.030} & 0.707\pmse{.028} & 0.724\pmse{.030} \\
    Material             & 0.960\pmse{.012} & 0.973\pmse{.006} & 0.970\pmse{.007} & 0.975\pmse{.006} \\
    Calligraphy, easy    & 0.643\pmse{.025} & 0.403\pmse{.030} & 0.679\pmse{.028} & 0.597\pmse{.028} \\
    Calligraphy, hard    & 0.710\pmse{.023} & 0.381\pmse{.029} & 0.665\pmse{.023} & 0.570\pmse{.034} \\
    \bottomrule
  \end{tabular}
  \caption{\textbf{Integration by requested style.}
    The glyph-conditioned model loses the most integration when the prompt asks for calligraphy, whose letterforms differ most from the glyph, and the student recovers most of it without a glyph.
    Pass rate of the text checklist on the 540 core prompts, by the style axis of \bench, mean $\pm$ SE.
    Base and \model receive no glyph.}
  \label{tab:style}
\end{table}

\paragraph{Edit similarity.}
\Cref{tab:ned} reports the edit similarity on real words (\cref{supp:scoring}) for the models of \cref{tab:main} and Stage~1 at full strength.
\model trails its teacher by $0.169 \pm 0.030$ in exact match, but only by $0.029 \pm 0.015$ in edit similarity.
A model that renders no correct word still scores above zero, because the letters that the judge reads partly overlap with the target.

\begin{table}[t]
  \centering
  \footnotesize
  \setlength{\tabcolsep}{4pt}
  \begin{tabular}{@{}lcc@{}}
    \toprule
    Model & Glyph & 1$-$NED $\uparrow$ \\
    \midrule
    \multicolumn{3}{@{}l}{\textit{Text-to-image models}} \\
    FLUX.2-Klein~\cite{flux2klein}         & \xmark & 0.132\pmse{.007} \\
    Qwen-Image-2512~\cite{wu2025qwenimage} & \xmark & 0.290\pmse{.010} \\
    Ideogram~4~\cite{ideogram4}            & \xmark & 0.580\pmse{.023} \\
    \midrule
    \multicolumn{3}{@{}l}{\textit{FLUX.2-Klein trained on our data}} \\
    Caption-only                           & \xmark & 0.736\pmse{.013} \\
    Stage~1 ($\alpha = 1$)                 & \cmark & 0.893\pmse{.013} \\
    Stage~1 ($\alpha = 0.4$), teacher      & \cmark & 0.848\pmse{.015} \\
    Stage~1 ($\alpha = 1$)                 & \xmark & 0.149\pmse{.007} \\
    \model (ours)                          & \xmark & 0.819\pmse{.013} \\
    \bottomrule
  \end{tabular}
  \caption{\textbf{Edit similarity on real words.}
    $1 - \text{NED}$ on the 405 real-word prompts, mean $\pm$ SE, read by Gemma.
    The refused prompts of Ideogram~4 count, and the judge reads the refusal card.
    Glyph: whether the glyph is given at inference.}
  \label{tab:ned}
\end{table}

\paragraph{Aesthetic score.}
\Cref{tab:aesthetic} reports the LAION aesthetic score (\cref{supp:scoring}) of the base model, of the models of \cref{tab:main} trained on our data, and of Stage~1 at full strength, and its change from the base model.
\model loses $0.040 \pm 0.011$, the least of the models trained on our data, and scores higher than its teacher ($+0.067 \pm 0.009$).
Stage~1 at full strength loses 0.162 with its glyph, and the caption-only model 0.266.

\begin{table}[t]
  \centering
  \footnotesize
  \setlength{\tabcolsep}{4pt}
  \begin{tabular}{@{}lccc@{}}
    \toprule
    Model & Glyph & LAION $\uparrow$ & $\Delta$LAION $\uparrow$ \\
    \midrule
    FLUX.2-Klein~\cite{flux2klein}         & \xmark & 4.884\pmse{.015} & -- \\
    \midrule
    \multicolumn{4}{@{}l}{\textit{FLUX.2-Klein trained on our data}} \\
    Caption-only                           & \xmark & 4.618\pmse{.017} & $-$0.266\pmse{.013} \\
    Stage~1 ($\alpha = 1$)                 & \cmark & 4.722\pmse{.016} & $-$0.162\pmse{.011} \\
    Stage~1 ($\alpha = 0.4$), teacher      & \cmark & 4.777\pmse{.015} & $-$0.107\pmse{.009} \\
    Stage~1 ($\alpha = 1$)                 & \xmark & 4.746\pmse{.016} & $-$0.139\pmse{.011} \\
    \model (ours)                          & \xmark & 4.844\pmse{.016} & $-$0.040\pmse{.011} \\
    \bottomrule
  \end{tabular}
  \caption{\textbf{Aesthetic score.}
    \model stays closest to the base model among the models trained on our data.
    LAION aesthetic score, and its change from the base FLUX.2-Klein ($\Delta$LAION), paired over the same prompts and seeds, mean $\pm$ SE.
    Glyph: whether the glyph is given at inference.}
  \label{tab:aesthetic}
\end{table}

\paragraph{Ideogram~4: refusals and rendered prompts.}
For a refused prompt, Ideogram~4 returns a gray card that reads \emph{Image blocked by safety filter}.
Every prompt in \bench describes an ordinary scene, yet the refusals are most frequent for text-free prompts, where 73\% of the text-inviting scenes and 53\% of the negations are refused.
On the 278 real-word prompts that it does render, Ideogram~4 spells 0.680 of the words exactly, against 0.500 for \model on the same prompts ($-0.180 \pm 0.037$), at a slightly higher integration ($0.828$ against $0.786$).
On pseudo-words, however, the two are within noise (0.296 against 0.408, $+0.112 \pm 0.063$), and \model follows the same prompts more closely (4.21 against 3.91).

\paragraph{Results by axis.}
\Cref{tab:per_axis} breaks real-word accuracy and integration down by the levels of every axis of \bench.
\model spells frequent words, rare words, and proper nouns about equally well (0.504, 0.522, and 0.511), whereas its teacher spells frequent words best (0.793), so the gap between them is largest on frequent words ($-0.289 \pm 0.049$) and within noise on proper nouns ($-0.053 \pm 0.052$) and pseudo-words ($+0.030 \pm 0.046$).
Letters in 3D or made of a material are among the hardest to spell for the models trained on our data, yet the easiest to integrate.
For the base model, the teacher, and \model alike, integration is lowest on textiles, stitching, deformed or partly occluded surfaces, and calligraphy, so their difficulty does not come from our training.
Relative to the base model, \model loses the most integration on printed text ($-0.215 \pm 0.032$) and is within noise of it on carved, embossed, and stitched text.
Ideogram~4 writes the requested number on 20 of the 24 prompts with Western digits that it renders, but on none of the 26 with Arabic-Indic digits.

\begin{table*}[!t]
  \centering
  \footnotesize
  \setlength{\tabcolsep}{4pt}
  \begin{tabular}{@{}llrccccccccc@{}}
    \toprule
    & & & \multicolumn{4}{c}{Real-word exact match $\uparrow$} & \multicolumn{5}{c}{Integration $\uparrow$} \\
    \cmidrule(lr){4-7} \cmidrule(l){8-12}
    Axis & Level & $n$ & Ideogram~4 & Caption-only & Teacher & \model & Base & Ideogram~4 & Caption-only & Teacher & \model \\
    \midrule
    Length            & $\le$5 letters    & 134 & 0.46 & 0.32 & 0.67 & 0.60 & 0.83 & 0.58 & 0.54 & 0.82 & 0.81 \\
                      & 6--10 letters     & 135 & 0.40 & 0.33 & 0.70 & 0.49 & 0.84 & 0.57 & 0.46 & 0.82 & 0.79 \\
                      & 2--4 words        & 133 & 0.56 & 0.14 & 0.67 & 0.45 & 0.82 & 0.58 & 0.45 & 0.80 & 0.75 \\
    \midrule
    Lexical source    & frequent          & 135 & 0.58 & 0.21 & 0.79 & 0.50 & 0.83 & 0.59 & 0.48 & 0.81 & 0.76 \\
                      & rare              & 134 & 0.44 & 0.26 & 0.69 & 0.52 & 0.82 & 0.54 & 0.48 & 0.79 & 0.76 \\
                      & proper noun       & 133 & 0.40 & 0.32 & 0.56 & 0.51 & 0.84 & 0.56 & 0.49 & 0.83 & 0.80 \\
                      & pseudo-word       & 135 & 0.21 & 0.16 & 0.36 & 0.39 & 0.82 & 0.62 & 0.47 & 0.82 & 0.80 \\
    \midrule
    Digits            & Western           &  40 & 0.50 & 0.15 & 0.53 & 0.47 & 0.96 & 0.57 & 0.59 & 1.00 & 0.99 \\
                      & Arabic-Indic      &  40 & 0.00 & 0.12 & 0.40 & 0.38 & 0.98 & 0.60 & 0.55 & 0.96 & 0.98 \\
    \midrule
    Text--carrier fit & congruent         & 118 & 0.50 & 0.31 & 0.77 & 0.62 & 0.78 & 0.53 & 0.46 & 0.77 & 0.76 \\
                      & neutral           & 120 & 0.44 & 0.23 & 0.68 & 0.41 & 0.82 & 0.62 & 0.43 & 0.81 & 0.76 \\
                      & incongruent       & 119 & 0.39 & 0.23 & 0.61 & 0.49 & 0.82 & 0.49 & 0.44 & 0.79 & 0.74 \\
                      & overlaid          &  45 & 0.71 & 0.33 & 0.62 & 0.58 & 0.98 & 0.85 & 0.80 & 1.00 & 1.00 \\
    \midrule
    Carrier           & signage           &  51 & 0.33 & 0.20 & 0.78 & 0.49 & 0.85 & 0.47 & 0.50 & 0.83 & 0.82 \\
                      & packaging         &  50 & 0.50 & 0.22 & 0.74 & 0.58 & 0.85 & 0.62 & 0.28 & 0.82 & 0.72 \\
                      & print             &  44 & 0.36 & 0.27 & 0.89 & 0.61 & 0.84 & 0.46 & 0.41 & 0.80 & 0.73 \\
                      & architecture      &  60 & 0.52 & 0.25 & 0.58 & 0.38 & 0.83 & 0.67 & 0.60 & 0.85 & 0.84 \\
                      & textile           &  54 & 0.56 & 0.28 & 0.59 & 0.48 & 0.65 & 0.50 & 0.30 & 0.66 & 0.63 \\
                      & handwriting       &  49 & 0.39 & 0.35 & 0.57 & 0.59 & 0.82 & 0.47 & 0.43 & 0.74 & 0.72 \\
                      & screens           &  49 & 0.41 & 0.22 & 0.71 & 0.43 & 0.83 & 0.57 & 0.55 & 0.82 & 0.80 \\
    \midrule
    Process           & printed           &  58 & 0.38 & 0.21 & 0.78 & 0.55 & 0.85 & 0.51 & 0.34 & 0.78 & 0.63 \\
                      & painted           &  58 & 0.45 & 0.33 & 0.81 & 0.64 & 0.87 & 0.52 & 0.44 & 0.82 & 0.80 \\
                      & carved            &  45 & 0.53 & 0.29 & 0.80 & 0.44 & 0.77 & 0.52 & 0.41 & 0.75 & 0.77 \\
                      & embossed          &  42 & 0.40 & 0.29 & 0.79 & 0.69 & 0.80 & 0.56 & 0.38 & 0.81 & 0.77 \\
                      & stitched          &  50 & 0.58 & 0.26 & 0.58 & 0.48 & 0.65 & 0.49 & 0.31 & 0.67 & 0.65 \\
                      & emissive          &  47 & 0.38 & 0.23 & 0.79 & 0.47 & 0.82 & 0.52 & 0.50 & 0.80 & 0.78 \\
                      & 3D letters        &  39 & 0.41 & 0.13 & 0.33 & 0.23 & 0.93 & 0.75 & 0.82 & 0.93 & 0.95 \\
                      & assembled         &  18 & 0.33 & 0.33 & 0.33 & 0.39 & 0.80 & 0.48 & 0.39 & 0.76 & 0.72 \\
    \midrule
    Geometry          & frontal           &  93 & 0.43 & 0.27 & 0.73 & 0.47 & 0.86 & 0.53 & 0.51 & 0.84 & 0.82 \\
                      & oblique           &  93 & 0.43 & 0.23 & 0.63 & 0.42 & 0.91 & 0.61 & 0.53 & 0.90 & 0.87 \\
                      & cylindrical       &  29 & 0.59 & 0.21 & 0.69 & 0.52 & 0.90 & 0.69 & 0.26 & 0.84 & 0.75 \\
                      & deformed          &  51 & 0.57 & 0.29 & 0.63 & 0.51 & 0.66 & 0.52 & 0.30 & 0.68 & 0.62 \\
                      & partly occluded   &  91 & 0.35 & 0.26 & 0.74 & 0.62 & 0.71 & 0.46 & 0.41 & 0.68 & 0.64 \\
    \midrule
    Scale             & dominant          & 134 & 0.57 & 0.24 & 0.66 & 0.56 & 0.84 & 0.84 & 0.44 & 0.79 & 0.74 \\
                      & medium            & 135 & 0.51 & 0.26 & 0.62 & 0.47 & 0.81 & 0.54 & 0.48 & 0.81 & 0.79 \\
                      & small             & 133 & 0.33 & 0.29 & 0.76 & 0.51 & 0.84 & 0.35 & 0.53 & 0.84 & 0.82 \\
    \midrule
    Placement         & none              & 135 & 0.55 & 0.27 & 0.72 & 0.55 & 0.84 & 0.65 & 0.47 & 0.84 & 0.81 \\
                      & grid cell         & 133 & 0.37 & 0.23 & 0.73 & 0.51 & 0.85 & 0.45 & 0.50 & 0.84 & 0.80 \\
                      & relative          & 134 & 0.50 & 0.28 & 0.60 & 0.48 & 0.80 & 0.63 & 0.47 & 0.77 & 0.73 \\
    \midrule
    Style             & none              & 181 & 0.46 & 0.27 & 0.75 & 0.52 & 0.87 & 0.55 & 0.43 & 0.84 & 0.81 \\
                      & attribute         &  46 & 0.52 & 0.28 & 0.74 & 0.52 & 0.75 & 0.54 & 0.46 & 0.71 & 0.72 \\
                      & material          &  84 & 0.57 & 0.24 & 0.49 & 0.42 & 0.96 & 0.80 & 0.81 & 0.97 & 0.97 \\
                      & calligraphy, easy &  45 & 0.36 & 0.29 & 0.71 & 0.64 & 0.64 & 0.40 & 0.28 & 0.68 & 0.60 \\
                      & calligraphy, hard &  46 & 0.39 & 0.26 & 0.70 & 0.50 & 0.71 & 0.47 & 0.29 & 0.67 & 0.57 \\
    \bottomrule
  \end{tabular}
  \caption{\textbf{Results by axis.}
    \model spells rare words and proper nouns as well as frequent ones, and loses the most integration on printed text.
    Real-word exact match and integration by level of every axis of \bench, on the prompts of \cref{tab:main}, read by Gemma; $n$: real-word prompts per level.
    Pseudo-word: exact match of the pseudo-word twins; Digits: the 80 digit prompts.
    Integration also counts the pseudo-word twins, with the levels of their real twins.
    With $n$ prompts, the SE is at most $0.5/\sqrt{n}$ (0.04 at $n = 135$, 0.12 at $n = 18$).
    FLUX.2-Klein, Qwen-Image-2512, and Stage~1 without its glyph render no correct Arabic and have no exact-match column; the teacher receives its glyph, and the refused prompts of Ideogram~4 count as failures.
    Overlaid text has no carrier, process, or geometry.}
  \label{tab:per_axis}
\end{table*}

\section{Limitations}
\label{supp:limitations}

Our results have three main limitations.
First, the student still trails its teacher by 0.169 in real-word accuracy, and its remaining errors, such as a single wrong letter or a misplaced dot, can change the word (\cref{supp:failures}).
Second, \bench relies on VLM judges: both autocorrect about a third of one-letter misspellings (\cref{sec:benchmark_trust}), and they disagree on whether a calligraphic style is matched, so we report style only through integration.
Third, we train and evaluate at $512 \times 512$ pixels and on a single new script.
Because only the glyph font, the training corpus, and the instantiation of \bench depend on the language, extending the framework to other scripts, such as Devanagari or Thai, is a natural direction for future work.

\section{Failure Cases}
\label{supp:failures}

\begin{figure*}[t]
  \centering
  \includegraphics[width=\textwidth]{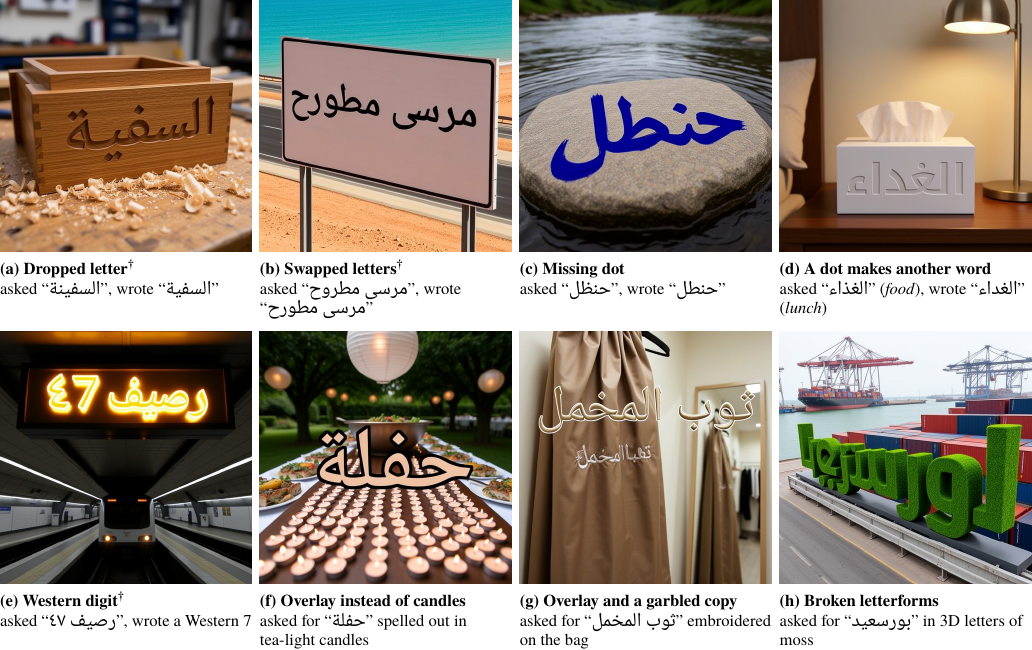}
  \caption{\textbf{Failure cases of \model.}
    Its errors range from single letters, which can change the word (a--d), and Western digits (e), to text overlaid instead of made by the requested process (f, g) and letters that lose their shape in a material (h).
    \dag: Gemma reads the image as correct.
    Each label gives the requested string and, for spelling errors, what \model wrote; all images are eval-split prompts of \bench at their benchmark seed.}
  \label{fig:failures}
\end{figure*}

\Cref{fig:failures} shows failures of \model, selected by hand to cover the types of error we observed.
According to Gemma, \model misspells 326 of its 620 core and digit images on the evaluation split; in 113 of them, the reading is within a normalized edit distance of 0.2 of the target.
Spelling errors include a dropped, swapped or undotted letter (a--c), which can turn the target into another word (d), and Western digits in place of Arabic-Indic ones (e).
Other errors concern the scene: \model sometimes overlays the text instead of making it by the requested process (f, g), and letters built from a material can lose their shape (h).
Gemma reads (a), (b) and (e) as correct, an instance of the autocorrection measured in \cref{tab:calibration}.
On generated images, however, the judges miss correct text more often than they accept misspelled text, so the real-word scores of \cref{tab:main} are conservative on balance (\cref{supp:calibration}).

\section{Additional Samples}
\label{supp:samples}

\begin{figure*}[p]
  \centering
  \includegraphics[width=\textwidth]{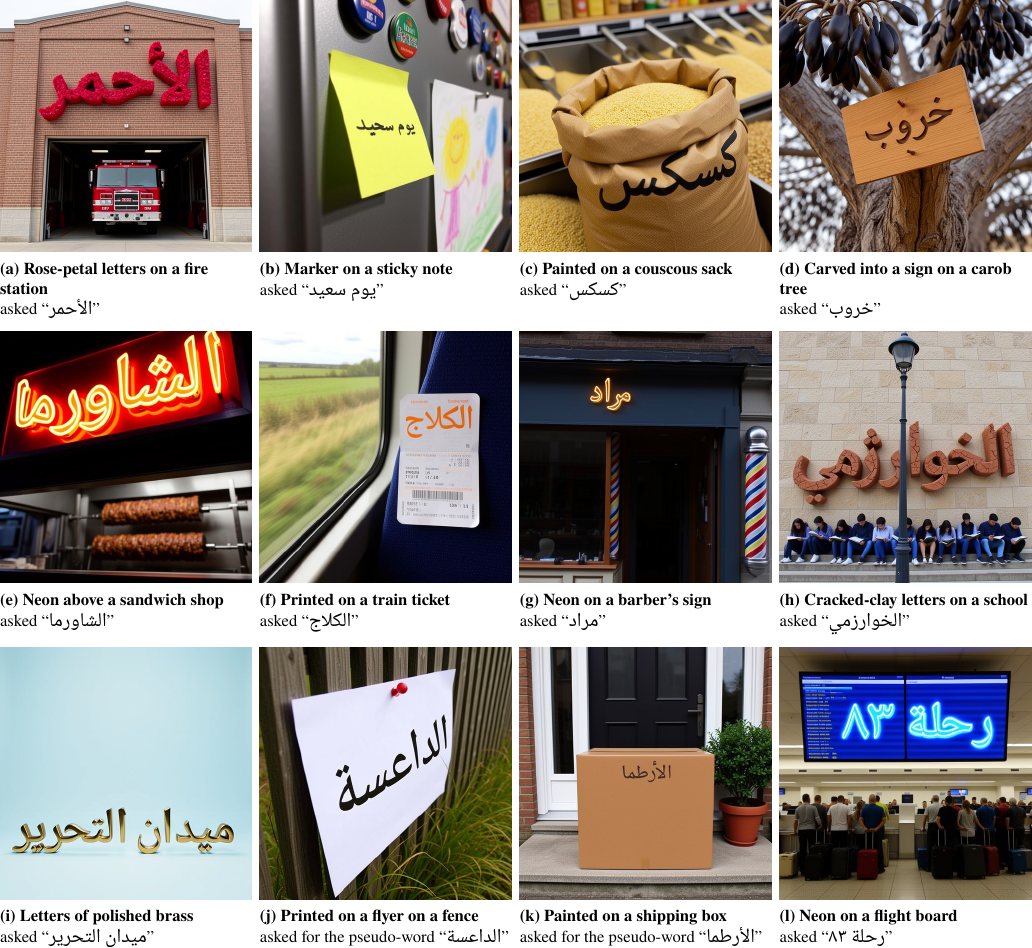}
  \caption{\textbf{Sample generations of \model.}
    Each label names the scene and the requested string.}
  \label{fig:samples}
\end{figure*}

\begin{figure*}[p]
  \centering
  \includegraphics[width=\textwidth]{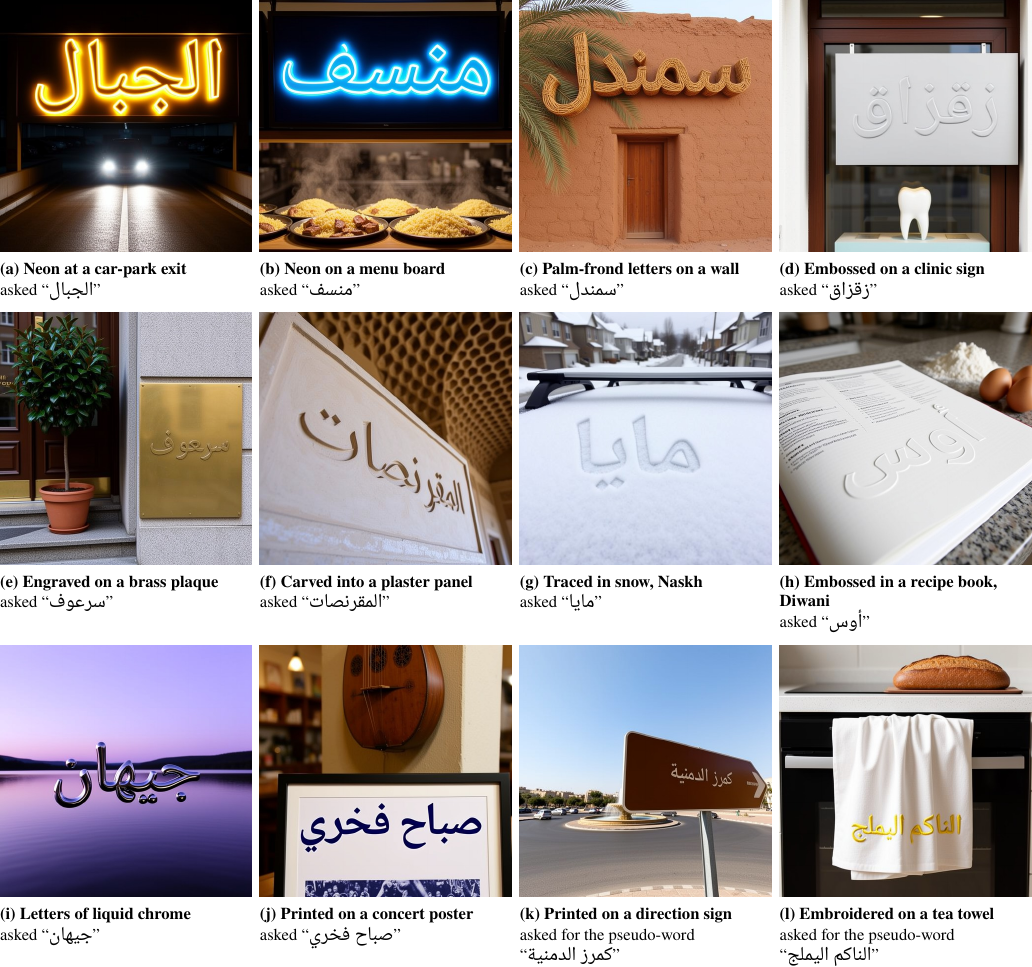}
  \caption{\textbf{More sample generations of \model.}
    Labeled as in \cref{fig:samples}.}
  \label{fig:samples2}
\end{figure*}

\begin{figure*}[p]
  \centering
  \includegraphics[width=\textwidth]{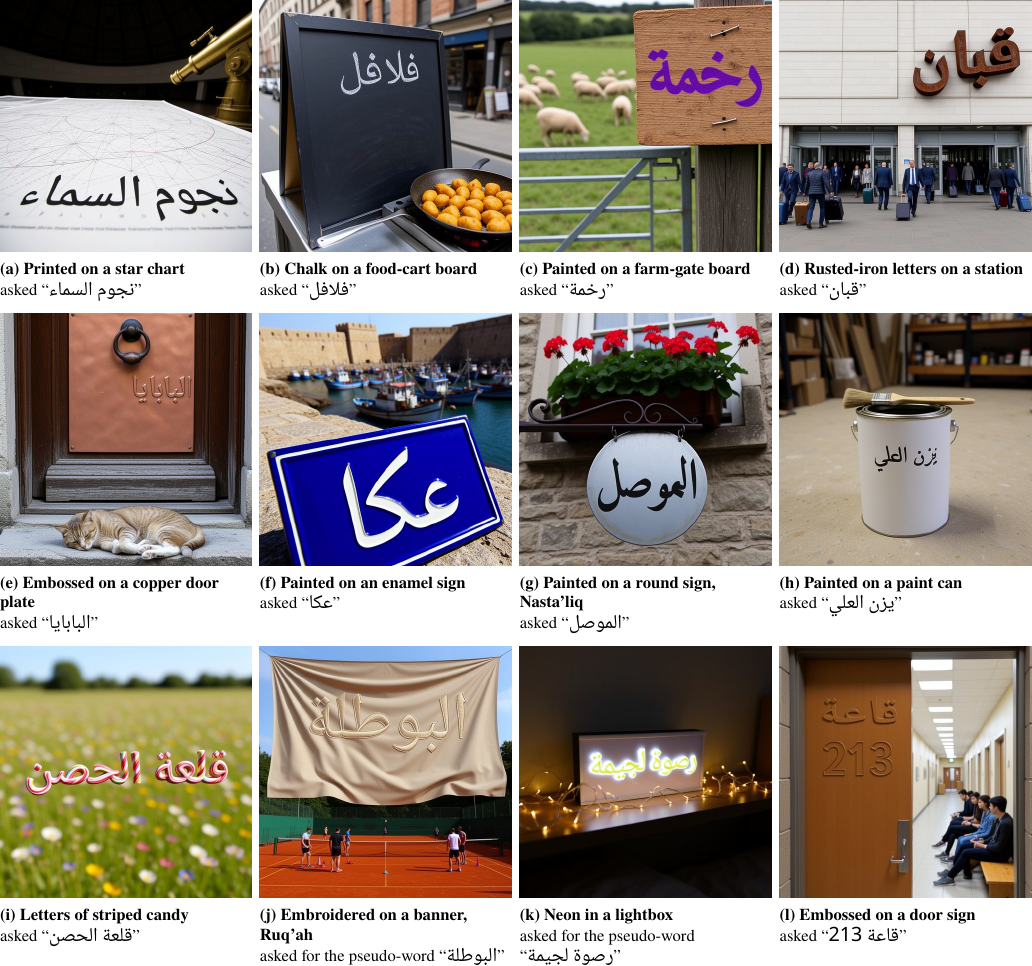}
  \caption{\textbf{More sample generations of \model (continued).}
    Labeled as in \cref{fig:samples}.}
  \label{fig:samples3}
\end{figure*}

\Cref{fig:samples,fig:samples2,fig:samples3} show sample generations of \model on prompts from the evaluation split of \bench.
They cover real words, proper nouns, pseudo-words and digits, on a range of carriers and rendering processes.

\end{document}